\documentclass[twocolumn]{reinpaper}
\usepackage{subcaption}
\usepackage{pifont,textcomp,wasysym,framed,soul}
\usepackage[normalem]{ulem}
\usepackage{cleveref}

\theoremstyle{plain}
\newtheorem{corollary}[theorem]{Corollary}
\newcommand{\Approach}[1]{\textit{AOCL}}
\newcommand{\Healthscore}[1]{\texttt{URGE}}
\newcommand{\Threshold}[1]{\texttt{Thr}}
\colorlet{REINPrimary}{black}
\colorlet{REINAccent}{black}
\colorlet{REINInk}{black}
\colorlet{REINMuted}{black}
\colorlet{REINForest}{black}
\colorlet{REINGold}{black}
\hypersetup{allcolors=black}
\makeatletter
\DeclareRobustCommand{\disclosurecite}[1]{\begingroup\@fileswfalse\citep{#1}\endgroup}
\makeatother
\newcommand{\new}[1]{#1}

\colorlet{newblue}{REINInk}
\definecolor{shadecolor}{rgb}{0.92,0.92,0.92}
\definecolor{darkgreen}{rgb}{0,0.5,0}
\setlist[itemize]{align=parleft,left=0pt..1em}
\newcommand{\takeaway}[2]{\par\vspace{2.5mm}\noindent
\begin{tikzpicture}
\node[draw=REINInk,line width=0.9pt,fill=white,rounded corners=1.2pt,
inner xsep=6pt,inner ysep=6pt,text width=\dimexpr0.97\columnwidth-12pt\relax,
align=left,font=\small] (tkbody) {\rule[-0.3ex]{0pt}{3.4ex}\ignorespaces #2};
\node[fill=white,text=black,font=\footnotesize\bfseries,
inner xsep=6pt,inner ysep=2.5pt,anchor=south west]
at ([xshift=4pt,yshift=0.3pt]tkbody.north west) {\strut #1};
\end{tikzpicture}\par\vspace{1.5mm}}
\title{Self-Adaptive Online Continual Learning with Certified Timeliness on Embedded GPUs}
\author{Zexin Li\textsuperscript{1}\quad Nikil Dutt\textsuperscript{2}\quad
Jun Sheng\textsuperscript{3}\quad Arvind Easwaran\textsuperscript{1}\quad Cong Liu\textsuperscript{3}}
\reinaffiliation{\textsuperscript{1}College of Computing and Data Science, Nanyang Technological University, Singapore\\
\textsuperscript{2}Department of Computer Science, University of California, Irvine, USA\\
\textsuperscript{3}University of California, Riverside, USA}
\reinemails{zexin.li@ntu.edu.sg; dutt@uci.edu; junsheng@engr.ucr.edu;\\
arvinde@ntu.edu.sg; congl@ucr.edu\quad{\normalfont (Cong Liu, corresponding author)}}
\reinshorttitle{AOCL: Self-Adaptive Online Continual Learning}
\reintrack{ONLINE CONTINUAL LEARNING / REAL-TIME EMBEDDED SYSTEMS}
\reinstatus{RESEARCH PREPRINT}
\reinkeywords{Online continual learning; embedded GPU; real-time systems; self-adaptive runtime; deadline-aware scheduling; edge intelligence}
\renewcommand{\reinlabname}{AOCL}
\reinhidepartner
\makeatletter
\renewcommand{\rein@headerleft}{AOCL}
\renewcommand{\rein@footerleft}{AOCL\ / \rein@status}
\renewcommand{\rein@brandrow}{\noindent\begin{minipage}[c]{.28\textwidth}\centering
\includegraphics[width=\linewidth,height=32pt,keepaspectratio]{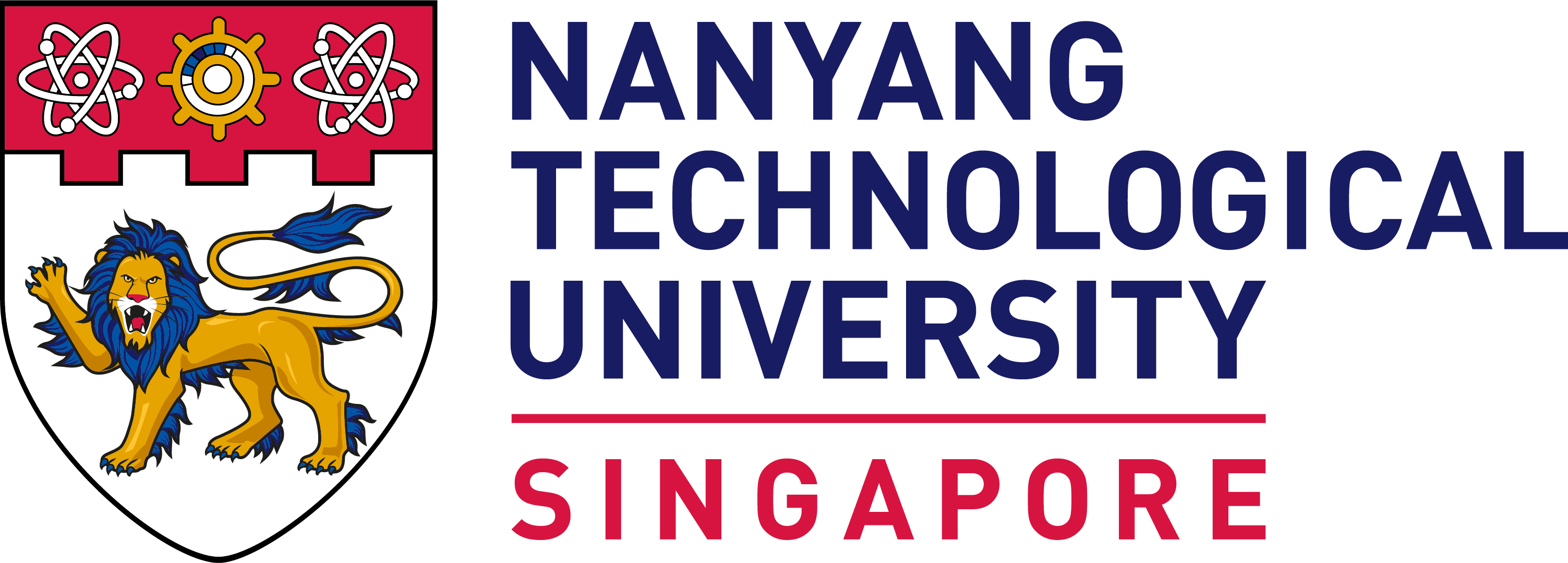}\end{minipage}\hfill
\begin{minipage}[c]{.28\textwidth}\centering
\includegraphics[width=\linewidth,height=32pt,keepaspectratio]{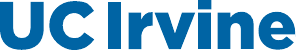}\end{minipage}\hfill
\begin{minipage}[c]{.28\textwidth}\centering
\includegraphics[width=\linewidth,height=32pt,keepaspectratio]{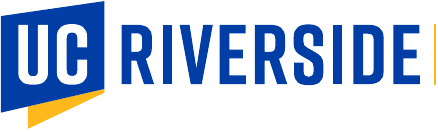}\end{minipage}\par\kern 6pt}
\makeatother

\begin{document}
\maketitle
\begin{abstract}

Online continual learning (OCL) lets safety-critical autonomous embedded systems adapt to environments that shift faster than fleet-trained models or cloud round-trips can follow.
Perception must meet hard sub-second deadlines on one embedded GPU shared with training, yet existing runtimes serialize or coarsely alternate the two, underusing the GPU with no inference-timing guarantee.
We present \Approach{}, a self-adaptive runtime co-running OCL training and inference that is timing-scoped, practical, and generalizable.
Its Unified Adaptation Metric (UAM) couples streaming-accuracy drift to training-batch granularity; a lightweight feedback controller co-schedules both. \new{Analysis bounds state recurrence, constant-sign sweeps, and per-window execution demand. Arrival-curve analysis gives inference-delay certificates under an explicit service contract; board measurements assess that contract under bursts and deadline changes.}
On Jetson Orin Nano and AGX Orin, \Approach{} achieves up to 11.6$\times$ and on average 5.15$\times$ higher training throughput than the strongest serialized and alternating baselines, with the lowest or tied-lowest deadline-miss rate in 13 of 15 measurements. Case studies on a high-fidelity driving simulator and a physical soft robot confirm practicality.
\end{abstract}

\section{Introduction}

An off-road robot encounters terrain absent from its fleet's training logs. An inspection drone revisits an industrial site whose appearance has changed since its last survey. In both cases, the perception model must learn from the new observations while its predictions continue to guide actuation. With intermittent connectivity, waiting for the fleet to collect data, retrain a model, and send it back can leave the robot using a stale model for the rest of its mission. Online continual learning (OCL) updates the model on device as samples arrive. Applications include streaming object recognition~\citep{pellegrini2020latent}, person re-identification~\citep{ye2024person}, and robotic manipulation~\citep{lee2024incremental}.

On an embedded platform, \emph{inference must meet hard sub-second control deadlines} and \emph{adaptation must keep pace with distribution shift}. The first requirement concerns the response time of each perception request. The second concerns how soon an observation can influence the model used for subsequent predictions. OCL algorithms~\citep{chaudhry2019continual,aljundi2019gradient,lopez2017gradient,chaudhry2018efficient} mitigate catastrophic forgetting but typically assume sequential evaluation and training. The runtime must meet both requirements within one board's compute, memory, and energy budgets.

\begin{figure*}[!tbp]
    \centering
    \begin{subfigure}[b]{0.25\textwidth}
        \includegraphics[width=\textwidth]{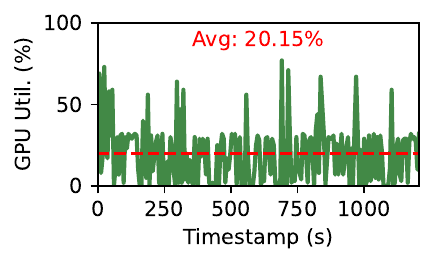}
        \caption{{Avalanche} (sequential)}
    \end{subfigure}\hspace*{-0.5em} \begin{subfigure}[b]{0.25\textwidth}
        \includegraphics[width=\textwidth]{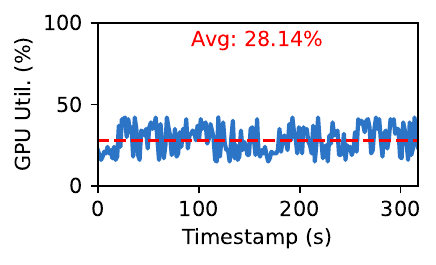}
        \caption{{Default Alternation}}
    \end{subfigure}\hspace*{-0.5em}
    \begin{subfigure}[b]{0.25\textwidth}
        \includegraphics[width=\textwidth]{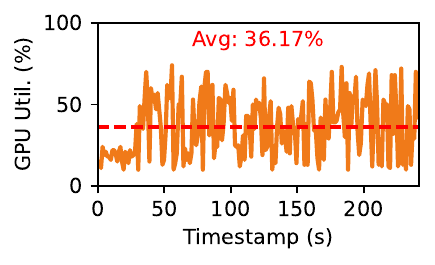}
        \caption{{\Approach{}$_{basic}$}}
    \end{subfigure}\hspace*{-0.5em}
    \begin{subfigure}[b]{0.25\textwidth}
        \includegraphics[width=\textwidth]{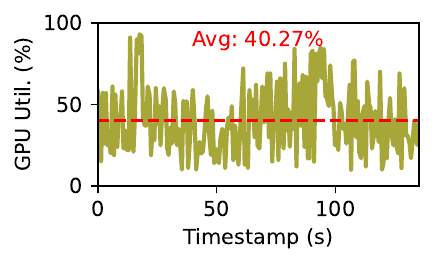}
        \caption{{\Approach{}}}
    \end{subfigure}
    \caption{GPU utilization for ResNet-20 on Jetson AGX Orin under four schedules for experience replay. The horizontal line in each trace marks mean utilization. Panels (a) and (b) serialize or alternate training and evaluation, while panels (c) and (d) run the workers concurrently with fixed and adaptive settings, respectively.}
    \label{fig:parallel_opportunies}
\end{figure*}

\new{Training and inference submit non-preemptive kernels to the same embedded GPU. Inference may arrive just after a training kernel starts and wait for that kernel to finish. Serializing whole training and evaluation phases avoids contention but leaves idle gaps (Fig.~\ref{fig:parallel_opportunies}a). Alternating at a fixed cadence retains many of those gaps (Fig.~\ref{fig:parallel_opportunies}b). Both the fixed-configuration baseline ($\Approach{}_{basic}$) and the adaptive scheduler overlap training and evaluation. This raises mean utilization (Fig.~\ref{fig:parallel_opportunies}c--d), but utilization alone says little about how long a newly released request will wait.} The horizontal lines give the mean for ResNet-20 on AGX Orin with CORe50 workloads.

\new{Multi-GPU systems such as Ekya~\citep{bhardwaj2022ekya}, RECL~\citep{khani2023recl}, and AdaInf~\citep{shubha2023adainf} coordinate retraining and inference over longer scheduling windows. A server can allocate GPU resources across models. On a robot, the two workers share one device, and a scheduling decision that improves throughput over a training window can still delay an individual perception request past its deadline. This raises two questions. How should the runtime choose when and how much to train as the stream changes? Under what assumptions can it bound the delay that training imposes on inference?}

\noindent\textbf{Our Approach.} \Approach{} (Adaptive Online Continual Learning) addresses the first question with feedback from completed adaptation windows. A larger training batch can process more samples per second, yet delay the next update and reduce the accuracy seen by arriving samples. Spacing training steps farther apart leaves more time for inference between updates, but the model may then adapt too slowly to a changing stream. The runtime must choose the batch size and interval together.

The Unified Adaptation Metric (UAM) combines two observations available to the learner. Streaming accuracy measures the quality of its current predictions. Adaptation latency measures the time from the first sample's enqueue through application of the model update. We normalize this latency to a configurable budget so that one weight specifies the relative importance of accuracy and latency. The Dynamic Adaptive Scheduler uses the sign of the change in UAM to adjust the training batch size and alternation interval and to select a throughput- or accuracy-oriented policy. It exchanges metrics and commands with the learner through lock-free shared memory. Signal callbacks apply updates at training-iteration boundaries.

\noindent\textbf{Why a scalar controller?} The distribution the robot will encounter is unknown at deployment. Predicting the accuracy of candidate settings would require a model of how its learner responds to a changing stream. Training a separate scheduling policy on the device would consume resources needed for perception and adaptation. The sign rule needs only measurements from successive windows and draws its commands from a finite set. A deployment can therefore enumerate the permitted settings and analyze how far the controller can move during a run of improving or declining utility.

\new{The second question requires a separate timing model. UAM measures an entire adaptation window, whereas the deadline applies to each released inference request. Our analysis assumes that inference stays eligible for service and, after at most one in-flight training kernel, has priority until its queue empties. Execution bounds must include dispatch costs. Even if the long-run arrival rate leaves capacity for training, each request's relative deadline must accommodate residual kernel blocking, queued inference work ahead of it, and its own execution. The same reasoning explains why a safeguard command alone cannot guarantee an immediate recovery. The worker applies it at an iteration boundary, and requests queued during the transition still need service. We use board measurements to examine where the service assumptions hold and how batch size, start-up behavior, and evaluation gating affect the resulting bounds.}

We make three contributions.

\begin{itemize}[leftmargin=10pt]
\item \textbf{Adaptive runtime.} \Approach{} integrates with Avalanche and adjusts training batch size, update interval, and alternation policy on one embedded GPU. \new{We evaluate one default controller setting across five benchmarks, four OCL algorithms, and five backbones.}

\item \new{\textbf{Timing analysis.} Under an explicit inference-service contract, we bound inference delay for periodic and bursty arrivals, identify configurations that satisfy multiple deadlines, and account for worker actuation and queued work when deadlines change.}

\item \textbf{Hardware evaluation.} With ResNet-20 on two Jetson platforms, \Approach{} averages $5.15\times$ the training throughput of sequential Avalanche (peak $11.6\times$). On AGX Orin, it achieves the lowest or tied-lowest deadline-miss rate in 13 of 15 benchmark--deadline pairs. \new{We also measure how cold starts and training algorithms affect the profiled timing bounds.}
\end{itemize}

\section{Background}
\label{sec:ocl_background}

In online continual learning, a model predicts on incoming samples and learns incrementally from the stream. As the data distribution changes, training on recent samples can degrade performance on earlier ones, a phenomenon called catastrophic forgetting~\citep{aljundi2019gradient,chaudhry2018efficient}. Experience Replay (ER)~\citep{chaudhry2019continual} keeps a buffer of earlier samples and mixes them with new examples during training.

We measure prediction quality by \emph{streaming accuracy} (SA), the fraction of stream inputs classified correctly, and learning speed by \emph{training throughput} (QPS), the number of training samples processed per second. Inference response time is measured separately for each request, from release to completion.

\begin{figure}[!tbp]
\centering
\includegraphics[width=\columnwidth]{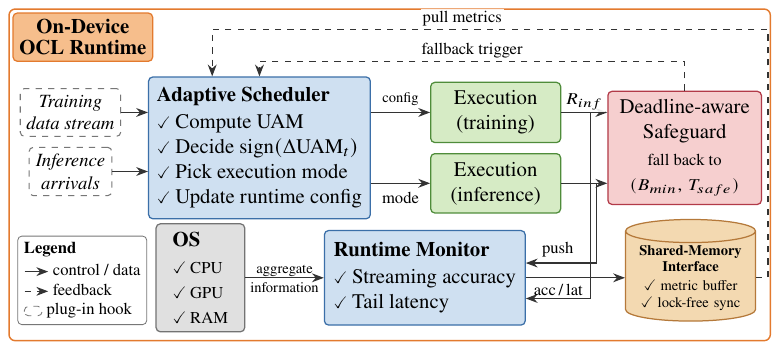}
\caption{High-level design of the \Approach{} toolchain.}
\label{fig:overview}
\end{figure}
\section{Methodology}

\subsection{System Overview}

The training and evaluation workers share metrics with the scheduler, which adjusts batch size, update interval, and alternation policy (Fig.~\ref{fig:overview}). Claude Opus 5.5~\disclosurecite{claudeopus55} and Fable 5.2~\disclosurecite{fable52} assisted our code development.

\new{Training and evaluation run in separate OS processes using the default NVIDIA driver with NVIDIA Multi-Process Service disabled. Shared host memory carries metrics, commands, and model-publication metadata. To publish an update, the trainer writes the new tensors into the inactive model buffer and atomically switches the active pointer. The previous buffer can be reused only after all readers of that snapshot have finished, including their outstanding GPU work. Every $100$\,ms the scheduler reads worker metrics and signals a configuration change through \texttt{SIGUSR1} when needed. Once a change is observable in those metrics, the next poll occurs within one period. The worker applies the command at its next training-iteration boundary. Actuation delay includes command delivery and handling plus the remaining wait for that boundary, including interference and dispatch gaps.}

\subsection{Execution Model and Alternation Granularity}
\label{sec:exec_model}
\new{\Approach{} shares one GPU between an inference task $\tau_{inf}$, with release period $P_{inf}$ and relative deadline $D_{inf}$, and a training task $\tau_{train}$, with one step per alternation interval $T$. We use $D_{inf}=P_{inf}$ as the representative case. The controller ticks every $\Delta=T_q=100$\,ms, where $T_q$ is the interval quantization unit. Its outputs are the training batch size $B$, interval $T$, and alternation policy $m$. Commands apply at the worker's next training-iteration boundary. Let $C_{train}(B)$ be the execution-demand bound for a complete training step and $C_{block}(B)$ the longest training-kernel bound. Sec.~\ref{sec:timeliness_analysis} states the service conditions under which inference incurs a single such blocking term.}

\subsection{Unified Adaptation Metric}
\label{sec:uam}

The Unified Adaptation Metric (UAM) weighs streaming accuracy ($SA$) against end-to-end latency ($L$) \new{at controller tick $t$, using the latest completed adaptation window:}

\begin{equation}
\label{eq:uam}
\text{UAM}_t = \omega \cdot SA_t - (1-\omega)\cdot \hat{L}_t,
\end{equation}
where \new{$SA_t$ is the observed streaming accuracy at tick $t$, }user-defined $\omega \in [0, 1]$ favors accuracy (higher $\omega$) or latency (lower $\omega$), and $\hat{L}_t$ normalizes latency by budget $L_{budget}$, $\hat{L}_t = L_t / L_{budget}$. $L_t$ spans one adaptation window (evaluating arriving samples plus one replay retraining step); $L_t$ is timed on a monotonic clock from first-sample enqueue until the update applies and the next evaluation may start.
$L_{\text{budget}}$ is user-defined; by default $L_{\text{budget}}$ equals the unmodified Avalanche pipeline's idle end-to-end latency on the same hardware/workload. {The linear UAM adds no non-linear scheduling overhead.}

\new{\noindent\textbf{Control signal.} At controller tick $t$, the scheduler uses the incremental utility
\begin{equation}
\label{eq:delta_uam}
\Delta\mathrm{UAM}_t=\mathrm{UAM}_t-\mathrm{UAM}_{t-1},
\end{equation}
with $\Delta\mathrm{UAM}_0=0$. Here $\mathrm{sign}(x)$ is $1$, $0$, or $-1$ for positive, zero, or negative $x$. The linear scalarization permits constant-cost evaluation from online metrics. The weight $\omega$ changes the resulting sign sequence and operating point; the finite-state bound applies to every sign sequence.

\subsection{Design Rationale}
\label{subsec:why_heuristic}
The sign rule gives a lightweight controller with explicit output bounds. Positive utility change increases both knobs; negative change decreases them; zero holds their values. A separate timing safeguard commands the preselected fallback $(B_{min},T_{safe})$, where $B_{min}$ is the minimum training batch and $T_{safe}$ is an admissible interval meeting the deployment's workload constraint at that batch. The fallback's timing guarantee additionally requires the continuous-inference service contract of Sec.~\ref{sec:timeliness_analysis}.}

\subsection{Dynamic Configuration}
\label{sec:dynamic_configuration}

Batch size ($B$) and alternation interval ($T$) are reconfigured from $\Delta \text{UAM}$:

\noindent\textbf{Batch Size Update:}
\begingroup\small
\begin{equation}
\label{eq:batch_update}
\begin{aligned}
B_{new} = \text{clip}\bigl(&\text{round}\bigl(B_{old} \cdot (1 + \gamma \cdot \text{sign}(\Delta \text{UAM}_t))\bigr),\\
&B_{min},\, B_{max}\bigr),
\end{aligned}
\end{equation}\endgroup
\new{where $\gamma\in[0,1]$ is the batch-update gain, $B_{old}$ and $B_{new}$ are the current and commanded batches, and integer bounds $B_{min},B_{max}$ define the permitted range. We use $\mathrm{clip}(x,a,b)=\min(b,\max(a,x))$ and nearest-integer $\mathrm{round}$ with ties to even.}

\noindent\textbf{Alternation Interval Update:}
\begingroup\small
\begin{equation}
\label{eq:timeslice_update}
\begin{aligned}
T^{new} = \text{clip}\Bigl(&\, T_q \cdot \text{round}\!\left( \tfrac{T^{old} \cdot (1 + \eta \cdot \text{sign}(\Delta \text{UAM}_t))}{T_q} \right),\\
&\, T_{min},\, T_{max} \Bigr),
\end{aligned}
\end{equation}\endgroup
\new{where $\eta\in[0,1]$ is the interval-update gain, $T^{old}$ and $T^{new}$ are the current and commanded intervals, and $T_{min},T_{max}$ are positive multiples of $T_q$. Rounding is applied in integer $T_q$ units.}

\new{\noindent\textbf{Admissible configurations.} Define the batch grid $B_{disc}=[B_{min},B_{max}]\cap\mathbb Z$ and interval grid $T_{disc}=\{jT_q:j\in\mathbb Z_{>0}\}\cap[T_{min},T_{max}]$, where $j$ is a positive integer. Their sizes are $N_B=B_{max}-B_{min}+1$ and $N_T=(T_{max}-T_{min})/T_q+1$. The configured region $\mathcal R=B_{disc}\times T_{disc}$ is read at start-up, enforced on each command, and logged with $T_q$. The controller's binary policy $m$ selects Throughput-oriented Alternation (TA) or Accuracy-oriented Alternation (AA). The finite command space is $\mathcal S=\mathcal R\times\{\mathrm{TA},\mathrm{AA}\}$. Worker actuation delay is accounted for separately from the tick period $\Delta$.}

\subsection{Dynamic Alternation}
\label{sec:dynamic_alternation}

Two policies atop \Approach{}$_{basic}$, \emph{Throughput-oriented Alternation} (TA) for training throughput (QPS) and \emph{Accuracy-oriented Alternation} (AA) for streaming accuracy (SA), keep parallel execution but temporarily gate evaluation on simple feedback.

\noindent\textbf{Throughput-oriented Alternation (TA).}
TA trains exclusively early in each task: with experience index $E_{curr}$ out of $E_{total}$ and priority fraction $\new{\alpha_{TA}} \in [0,1]$, it runs \emph{training-only} if
\begin{equation}
\label{eq:la_condition}
\frac{E_{curr}}{E_{total}} \le \new{\alpha_{TA}},
\end{equation}
then reverts to \Approach{}$_{basic}$, maximizing early plasticity and device utilization (default $\new{\alpha_{TA}}=0.1$).

\noindent\textbf{Accuracy-oriented Alternation (AA).}
AA defers evaluation until basic competence: with streaming accuracy $SA_t$ at time $t$ and threshold $\delta_{acc}\!\in(0,1)$, it runs \emph{training-only} while
\begin{equation}
\label{eq:aa_condition}
SA_t \le \delta_{acc},
\end{equation}
returning to \Approach{}$_{basic}$ once $SA_t>\delta_{acc}$, \new{with a maximum of $N_{max}=10$ controller checks before resuming evaluation;} we use $\delta_{acc}=0.1$.

$\Delta \text{UAM}_t$ also selects the policy:

\begin{itemize}[leftmargin=*]
    \item If $\Delta \text{UAM}_t > 0$ (improving), TA prioritizes training for fast adaptation.
    \item If $\Delta \text{UAM}_t \leq 0$ (degrading), AA suspends evaluation until streaming accuracy recovers to $\delta_{acc}$.
\end{itemize}

\noindent\textbf{Special cases.} $\omega = 0$ or $\omega = 1$ in Eq.~(\ref{eq:uam}) yields single-objective control, \new{and fixing $B,T$ with $\gamma=\eta=0$ while disabling evaluation gating yields $\Approach{}_{basic}$.}
\label{sec:downgrade}

\new{\noindent\textbf{Label-free operation.} The timing monitor uses latency observations independently of labels. Sec.~\ref{subsec:eval_labelfree} evaluates label-free utility signals.}

\subsection{Algorithm Details}

\new{At each tick, Algorithm~\ref{alg:main_method} reads the latest metrics. Let $R_{inf}(B)$ be the profiled inference-response bound at training batch $B$, and let $L_{inf,t}^{p}$ denote percentile $p$ of per-request release-to-completion latency in the monitor's current window. The notation $p99$ and $p99.9$ means the 99th and 99.9th percentiles. The configured threshold $L_{tail}^{max}$ limits these tail observations. A bound or tail-threshold violation issues the fallback command immediately; other ticks update utility and configuration. Each completed tick stores the current utility for the next difference. The prototype selects AA on fallback; the analytical certificate applies while inference remains continuously eligible. Sec.~\ref{sec:ablation_study} measures the additional delays introduced by TA/AA gating.}

\begin{algorithm}[!tbp]
\footnotesize
\caption{Dynamic Adaptive Scheduler}
\label{alg:main_method}
\begin{algorithmic}[1]
\Require Initial batch size $B$, alternation interval $T$, hyperparameters $\gamma,\eta,\omega$, \new{admissible region $\mathcal R$}, latency budget $L_{\text{budget}}$, accuracy threshold $\delta_{\text{acc}}$, inference deadline $D_{\text{inf}}$, tail-latency threshold $L_{\text{tail}}^{\max}$, safe configuration $(B_{\min}, T_{\text{safe}})$
\Ensure \new{Bounded configuration commands and an immediate fallback command on a monitored timing violation}
\State Compute initial $\mathrm{UAM}_0$ using Eq.~\eqref{eq:uam}
\While{system is running}
    \State \new{Read $SA_t,L_t$ and per-request tail metrics; compute $\mathrm{UAM}_t$}
    \If{$R_{\text{inf}}(B) > D_{\text{inf}}$ \textbf{or} $\new{L_{inf,t}^{p99}}\!>\!L_{\text{tail}}^{\max}$ \textbf{or} $\new{L_{inf,t}^{p99.9}}\!>\!L_{\text{tail}}^{\max}$}
    \State $B \gets B_{\min}$, $T \gets T_{\text{safe}}$
    \State Switch to Accuracy-oriented Alternation (AA)
    \State \new{Propagate fallback; store $\mathrm{UAM}_t$; \textbf{continue}}
    \EndIf \algannotation{Deadline-aware safeguards}
    \State Compute current $\mathrm{UAM}_t$ using Eq.~\eqref{eq:uam}
    \State Compute incremental $\Delta \mathrm{UAM}_t$ using Eq.~\eqref{eq:delta_uam}
    \If{$\Delta \mathrm{UAM}_t > 0$}
        \State Updated $B$ via Eq.~\eqref{eq:batch_update} \algannotation{Increase batch size}
        \State Updated $T$ via Eq.~\eqref{eq:timeslice_update} \algannotation{Increase alternation interval}
        \State Switch to Throughput-oriented Alternation (TA) based on Eq.~\eqref{eq:la_condition}
    \Else
        \State Updated $B$ via Eq.~\eqref{eq:batch_update} \algannotation{\new{Non-increasing batch size}}
        \State Updated $T$ via Eq.~\eqref{eq:timeslice_update} \algannotation{\new{Non-increasing interval}}
        \State Switch to Accuracy-oriented Alternation (AA) based on Eq.~\eqref{eq:aa_condition}
    \EndIf
    \State \new{Propagate updates; store $\mathrm{UAM}_t$ for the next tick}
\EndWhile
\end{algorithmic}
\end{algorithm}
\section{Timeliness Analysis}
\label{sec:timeliness_analysis}

\new{We analyze controller commands, execution demand, and inference response time under explicit timing assumptions.

\subsection{Execution Costs and Service Contract}
\label{subsec:exec_ops}
One inference request is one invocation at fixed inference batch $b_{inf}$ ($16$ in our deployment); $P_{inf}$ and arrival rates count these invocations. A per-frame contract additionally requires converting the sensor rate to an invocation rate under the batching policy and charging batch-assembly delay before release. Let $C_{inf}(b_{inf})$ and $C_{train}(B)$ bound the execution demand of a complete inference invocation and training step, respectively, including their kernel chains and charged dispatch overhead. These are worst-case execution-time (WCET) bounds in the analytical model. A sum of per-kernel bounds can supply a chain bound. Let $C_{swap}$, $C_{uam}$, and $C_{reconfig}$ bound the double-buffer swap, utility computation, and command delivery/handler work; these are $B$-independent. Waiting for worker actuation is a separate delay.

\textbf{H1} assumes sequential, non-preemptive execution within each stream. \textbf{H2} assumes a unit-rate, work-conserving server: inference is continuously eligible and served FIFO; after at most one in-flight training kernel, inference has priority until its queue empties. Host stalls, context switches, and dispatch gaps must fit the charged service budget. H2 supplies the single-blocking service guarantee used below. The prototype's cross-process traces characterize observed execution; certification requires validating H2 or substituting a measured conservative service bound. The hardware evaluation instantiates costs with observed maxima, so its envelopes are conditional on those values remaining upper bounds.

\subsection{State Recurrence and Constant-Sign Sweeps}
\label{subsec:controller_convergence}
Let $s^{(k)}=(B^{(k)},T^{(k)},m^{(k)})\in\mathcal S$ be the commanded configuration at tick $k$. The state count concerns these outputs; streaming metrics and worker execution remain external inputs.

\begin{proposition}[State Recurrence and Sweep Bounds]
\label{prop:convergence_rate}
Let $K_{transient}$ be the number of transitions until the first repeated commanded configuration. Then
\begin{equation}
K_{transient}\le |\mathcal S|=2N_BN_T.
\label{eq:k}
\end{equation}
For a nonzero constant-sign run with the safeguard inactive, let $K_B^{transient}$ and $K_T^{transient}$ be the transitions needed to sweep between the respective opposite boundaries. If $\gamma B_{min}>1/2$ and $\eta T_{min}>T_q/2$, then
\begin{align}
\label{eq:kbound_b}
K_B^{transient}&\le\left\lceil\frac{\ln(B_{max}/B_{min})}{\ln(1+\gamma-1/(2B_{min}))}\right\rceil,\\
\label{eq:kbound_t}
K_T^{transient}&\le\left\lceil\frac{\ln(T_{max}/T_{min})}{\ln(1+\eta-T_q/(2T_{min}))}\right\rceil.
\end{align}
These bounds apply in both sweep directions for $\gamma,\eta\in(0,1]$.
\end{proposition}
\begin{proof}
The first $|\mathcal S|+1$ outputs contain a repetition. For a rounded axis $x$ with minimum $a$, quantum $q$, and gain $g$, define $g_{eff}=g-q/(2a)>0$. Before clipping, an increasing update is at least $(1+g_{eff})x$ and a decreasing update is at most $(1-g_{eff})x$. Iteration gives the logarithmic increasing-sweep bound. Since $1-g_{eff}\le(1+g_{eff})^{-1}$, it also bounds the decreasing sweep. Clipping completes either sweep at its boundary.
\end{proof}
For example, set $B_{min}=16$ and $B_{max}=32$. Use interval limits $T_{min}=1$\,s and $T_{max}=10$\,s, with quantum $T_q=0.1$\,s. With $\gamma=\eta=0.5$, the batch and interval sweep bounds are $2$ and $7$ ticks, respectively. Joint enumeration from $(16,1\,\mathrm{s})$ with ties-to-even rounding and fallback to that initial pair gives $100$ batch--interval pairs, hence at most $200$ command states. The hardware experiments using $T\in[1,2]$\,s have their own, smaller region. State recurrence bounds revisits; constant-sign sweeps bound command motion. Worker completion additionally depends on actuation delay.

\subsection{Feasibility and Bounded Training Backlog}
\label{subsec:schedulability}
Fix $(B,T)$ and assume H1--H2, bounded execution costs, and a finite initial backlog. Inference releases periodically with $D_{inf}\le P_{inf}$; training releases once per $T$. With inference initially idle, its response-time bound is
\begin{equation}
\label{eq:rinf}
R_{inf}(B):=C_{inf}(b_{inf})+C_{block}(B),
\end{equation}
where $C_{block}(B)$ bounds the duration of the longest in-flight training kernel at batch $B$. Thus the minimum-batch deadline check is
\begin{equation}
\label{eq:boundary_feas}
C_{inf}(b_{inf})+C_{block}(B_{min})\le D_{inf}.
\end{equation}
The total execution-demand utilization is
\begin{equation}
\label{eq:util}
U(B,T):=\frac{C_{inf}(b_{inf})}{P_{inf}}+\frac{C_{train}(B)}{T}\le1.
\end{equation}
For $C_{inf}(b_{inf})<P_{inf}$, this condition is equivalent to
\begin{equation}
\label{eq:tmin}
T\ge T_{feas}(B):=\frac{C_{train}(B)}{1-C_{inf}(b_{inf})/P_{inf}}.
\end{equation}
A grid interval passes the utilization test exactly when $\max(T_{min},T_q\lceil T_{feas}(B)/T_q\rceil)\le T_{max}$. Dynamic reachability additionally depends on the coupled update maps.

\begin{proposition}[Boundary Feasibility and Bounded Backlog]
\label{prop:boundary_feas}
Under the fixed-configuration model above: (a) Eq.~(\ref{eq:boundary_feas}) ensures every periodic inference request meets its deadline at $B_{min}$, starting from an empty inference queue; (b) Eq.~(\ref{eq:util}) ensures bounded aggregate and training backlog.
\end{proposition}
\begin{proof}
(a) H2 bounds initial blocking by $C_{block}(B_{min})$. Completion within $D_{inf}\le P_{inf}$ leaves inference idle before the next release, so induction proves the claim. (b) Periodic releases generate at most $C_{inf}(b_{inf})+C_{train}(B)+U(B,T)u$ work in any interval of length $u>0$. Unit-rate work-conserving service and $U(B,T)\le1$ bound the backlog by this finite burst plus initial work.
\end{proof}
The safeguard selects a checked fallback. For arbitrary batch ranges, each candidate is evaluated explicitly; feasibility follows from the corresponding response-time and workload checks.

\begin{corollary}[Adaptation-Window Execution Demand]
\label{cor:window_bound}
Let $W_{window}^{WC}$ denote the worst-case execution demand of one inference invocation, one training update, and their controller operations. If $C_{train}(B)$ is non-decreasing over $B_{disc}$, then
\begin{equation}
\label{eq:window_bound}
\begin{aligned}
W_{window}^{WC}\le{}&C_{inf}(b_{inf})+C_{train}(B_{max})\\
&+C_{swap}+C_{uam}+C_{reconfig}.
\end{aligned}
\end{equation}
For general execution-time curves, a valid bound is
\begin{equation}
\label{eq:window_bound_max}
\begin{aligned}
W_{window}^{WC}\le{}&C_{inf}(b_{inf})+\max_{B\in B_{disc}}C_{train}(B)\\
&+C_{swap}+C_{uam}+C_{reconfig}.
\end{aligned}
\end{equation}
\end{corollary}
\begin{proof}
Add the component execution-demand bounds and maximize over the finite batch grid. Monotonicity reduces the maximum to $B_{max}$.
\end{proof}
This sum budgets work. The observed end-to-end latency $L_t$ additionally includes queueing, release spacing, and worker-boundary waits; its wall-clock bound requires a service analysis for that complete window.}

\nocite{avalanche1}

\new{\noindent\textbf{Scope of the guarantee.} The timing certificates assume continuous inference, the stated service contract, and valid execution bounds. TA/AA gating and cross-process dispatch are checked separately in the hardware evaluation.}

\new{
\section{Generalizing the Timing Context}
\label{sec:timing_context}

Sec.~\ref{sec:timeliness_analysis} assumes that $\tau_{inf}$ is released strictly periodically at $P_{inf}$ and that the relative deadline $D_{inf}$ is constant. Both suit a single sensor driving one perception loop but fail in other deployments of the same hardware: requests arrive in bursts when sensors are fused or a detector emits a variable number of regions of interest, and the deadline changes with the operating mode, as when autonomous driving stacks shorten their planning horizon~\citep{gog2022d3}. Runtime timing contracts are standard, via elastic task models~\citep{buttazzo1998elastic, buttazzo2002elastic} and online feedback schedulers~\citep{lu2002feedback}.

We replace periodic releases with an arrival curve and the constant deadline with a set of deadlines the deployment may enter, and state when \Approach{} remains certifiable across them. We call the pair $c = \langle D_{inf}, \alpha \rangle$ of a relative deadline and an arrival curve a \emph{timing context}, and write $\mathcal{S}_{safe}(c)$ for the controller configurations feasible under $c$.

\subsection{Arrival Curves and Burst Feasibility}
\label{subsec:arrival_curves}

Following real-time calculus~\citep{thiele2000rtc,leboudec2001network}, let $\alpha(u)$ bound the number of inference requests released in any half-open interval of length $u>0$, with $\alpha(0)=0$. The continuous time variable $u$ is distinct from the controller period $\Delta$. Under H2, inference receives the rate-latency service curve $\beta(u)=\max(0,u-C_{block}(B))$, measured in units of execution demand.

\begin{proposition}[Burst Feasibility]
\label{prop:burst_feasible}
For a fixed configuration satisfying H1--H2 and initially empty inference backlog, every request completes within relative deadline $D_{inf}$ if
\begin{equation}
\label{eq:burst_feasible}
\sup_{u>0}\bigl[\alpha(u)C_{inf}(b_{inf})+C_{block}(B)-u\bigr]\le D_{inf}.
\end{equation}
\end{proposition}
For every $u>0$, Eq.~(\ref{eq:burst_feasible}) gives $\alpha(u)C_{inf}(b_{inf})\le u+D_{inf}-C_{block}(B)\le\beta(u+D_{inf})$. Thus the horizontal deviation between the arrival-work envelope and the service curve is at most $D_{inf}$, which bounds every request's FIFO delay.

\begin{corollary}[Periodic Case]
\label{cor:periodic_recovery}
For period $P_{inf}$, $\alpha(u)=\lceil u/P_{inf}\rceil$. If $C_{inf}(b_{inf})\le P_{inf}$, the supremum is approached as $u\to0^+$, giving $C_{inf}(b_{inf})+C_{block}(B)\le D_{inf}$. At $B=B_{min}$ this is Eq.~(\ref{eq:boundary_feas}); for $C_{inf}(b_{inf})>P_{inf}$ the supremum diverges.
\end{corollary}

\begin{corollary}[Token-Bucket Form]
\label{cor:token_bucket}
For $\alpha(u)=\sigma+\rho u$ at $u>0$, let $\sigma\ge1$ bound the instantaneous burst in requests and $\rho\ge0$ bound the sustained request rate. If $\rho C_{inf}(b_{inf})\le1$, then Eq.~(\ref{eq:burst_feasible}) becomes
\begin{equation}
\label{eq:burst_closed}
\sigma C_{inf}(b_{inf})+C_{block}(B)\le D_{inf}.
\end{equation}
\end{corollary}
Indeed, the expression under the supremum is $\sigma C_{inf}(b_{inf})+C_{block}(B)+u(\rho C_{inf}(b_{inf})-1)$, whose supremum occurs in the limit $u\to0^+$. The burst is $\alpha(0^+)=\sigma$. For positive training demand, bounded backlog additionally requires
\begin{equation}
\label{eq:rate_general}
\rho C_{inf}(b_{inf})+\frac{C_{train}(B)}{T}\le1.
\end{equation}
This follows from the finite-burst aggregate-work argument of Prop.~\ref{prop:boundary_feas}. Eq.~(\ref{eq:rate_general}) specializes to Eq.~(\ref{eq:util}) for $\rho=1/P_{inf}$. A sustained-rate constraint combined with a finite burst controls backlog; Eq.~(\ref{eq:burst_closed}) separately controls delay. For example, the measured Orin and Nano curves at $B=32$, $T=1$\,s, and $\rho=30$ requests/s satisfy the rate condition with $\sigma=3$, while their delay bounds are $38.2$ and $49.6$\,ms against $D_{inf}=33.3$\,ms.

\subsection{Envelope Families and Common Configurations}
\label{subsec:universal_safety}
Let $\mathcal C$ be the deployment's set of timing contexts. For $c\in\mathcal C$, define $\mathcal S_{safe}(c)\subseteq\mathcal S$ by Eqs.~(\ref{eq:burst_feasible}) and~(\ref{eq:rate_general}), under continuous inference and the context\textquotesingle s arrival envelope. For the rate check, each context supplies a finite-burst bound $\alpha(u)\le\sigma+\rho u$. Enumeration gives a conditional certificate for each configuration. The set can be restricted further to commands reachable from the configured initial state.

\begin{proposition}[Common-Configuration Certificate]
\label{prop:universal_safety}
Define $\mathcal U=\bigcap_{c\in\mathcal C}\mathcal S_{safe}(c)$. A single configuration satisfies every context's fixed-configuration certificate exactly when $\mathcal U\ne\emptyset$. For two contexts $c,c'\in\mathcal C$, a common certified configuration exists exactly when $\mathcal S_{safe}(c)\cap\mathcal S_{safe}(c')\ne\emptyset$.
\end{proposition}
Both claims follow directly from set intersection. A transition protocol additionally accounts for carry-in backlog and arrivals spanning the switch. One sufficient protocol drains outstanding requests under their original deadlines, activates a common configuration, and starts the new arrival contract with an empty queue. Continuous-arrival transitions require an envelope covering the switch and its carry-in work.

\begin{corollary}[Fallback Selection]
\label{cor:bmin_rule}
A common fallback $(B_{min},T_{safe},m_{safe})$ must belong to $\mathcal U$, where $m_{safe}$ is a policy configuration with evaluation gating disabled. For token-bucket contexts, a sufficient offline check uses the smallest deadline, largest burst, and largest sustained rate in $\mathcal C$ in Eqs.~(\ref{eq:burst_closed}) and~(\ref{eq:rate_general}).
\end{corollary}
The $B,T$ pair is available only when those checks succeed; enumeration may select a different batch if the measured cost curves favor it.

\subsection{Mode-Change Latency and Exposure}
\label{subsec:mode_change}
A timing-context change is a real-time mode change~\citep{real2004mode,pedro1998schedulability}. Let $A_{max}$ bound command delivery through acknowledged worker actuation, including time to the next iteration boundary and interference during that wait.

\noindent\textbf{Reconfiguration delay.} Suppose a context-aware guard detects a change within $\Delta$ and commands a preselected configuration in $\mathcal U$. With acknowledged worker actuation bounded by $A_{max}$, the active configuration enters the new context\textquotesingle s certified set within $\Delta+A_{max}$. Detection at a controller tick reduces this bound to $A_{max}$. This sum bounds exposure to the previous configuration; requests queued during exposure require a carry-in analysis for their completion deadlines. A worker iteration longer than $\Delta$ can extend exposure over multiple ticks. The prototype's reactive guard (Alg.~\ref{alg:main_method}) and the context-aware arm of Sec.~\ref{subsec:eval_deadlines} are evaluated separately. Keeping every reachable command in $\mathcal U$ ensures configuration compatibility across contexts; the transition protocol supplies the corresponding arrival and backlog conditions.
}

\section{Evaluation}

\subsection{Experimental Setup}
\label{sec:experimental_setup}

\new{\noindent\textbf{Setup overview.} On NVIDIA Jetson AGX Orin and Orin Nano, we evaluate Experience Replay (ER), Gradient-based Sample Selection (GSS), Gradient Episodic Memory (GEM), and Averaged GEM (AGEM). Across five benchmarks and two robotic case studies, we use ResNet-20/50/101, MobileNetV1, and ViT-Tiny.} GPT-6.2 Astra~\disclosurecite{gpt62astra} assisted with editing the text and captions and arranging tables and figures.

\noindent\textbf{Baselines.} Avalanche~\citep{avalanche1} runs OCL sequentially. Default Alternation (DA) alternates training and evaluation round-robin. We adapt two multi-GPU server systems, Ekya~\citep{bhardwaj2022ekya} and RECL~\citep{khani2023recl}, to embedded OCL.
\new{We add deadline-aware preemption and per-instance throttling to DA, Ekya, and RECL for strict continuous inference (CI) and multi-instance execution. In Tab.~\ref{tab:baselines}, filled, half-filled, and empty circles mark full, partial, and absent support, respectively.}

\begin{figure*}[!tbp]
    \centering
    \includegraphics[width=\textwidth]{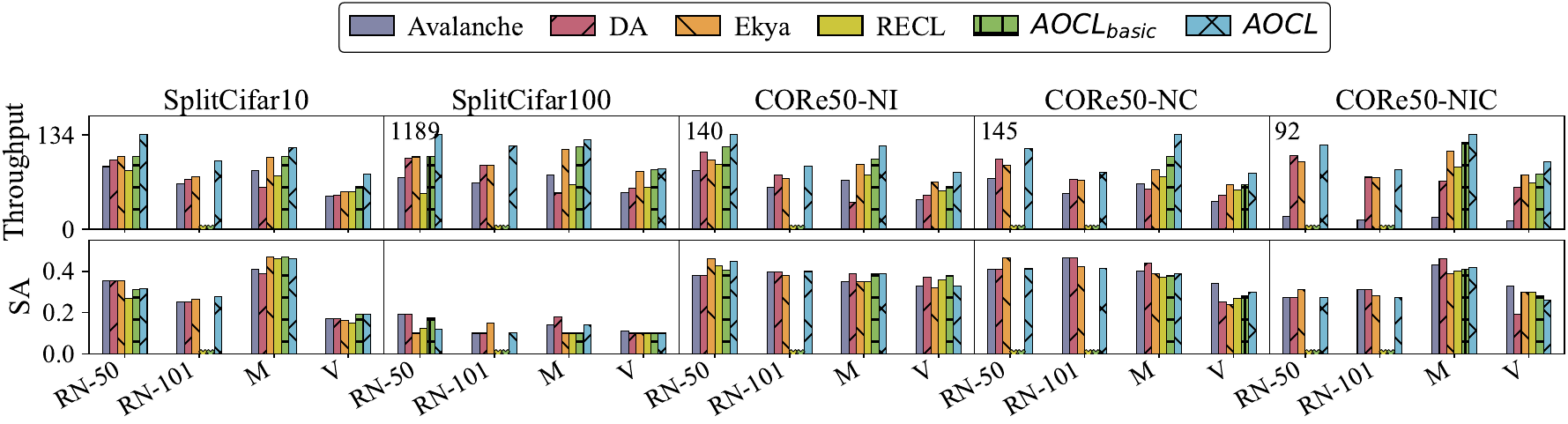}
    \caption{Training throughput (top) and streaming accuracy (bottom) for experience replay on five benchmarks. Within each panel, the four groups correspond to ResNet-50, ResNet-101, MobileNetV1, and ViT-Tiny. Comparing the two rows shows how throughput gains on each backbone relate to the accuracy of predictions made on the incoming stream.}
    \label{fig:overall_effectiveness_model}
\end{figure*}

\begin{figure}[!tbp]
    \centering
    \includegraphics[width=0.45\textwidth]{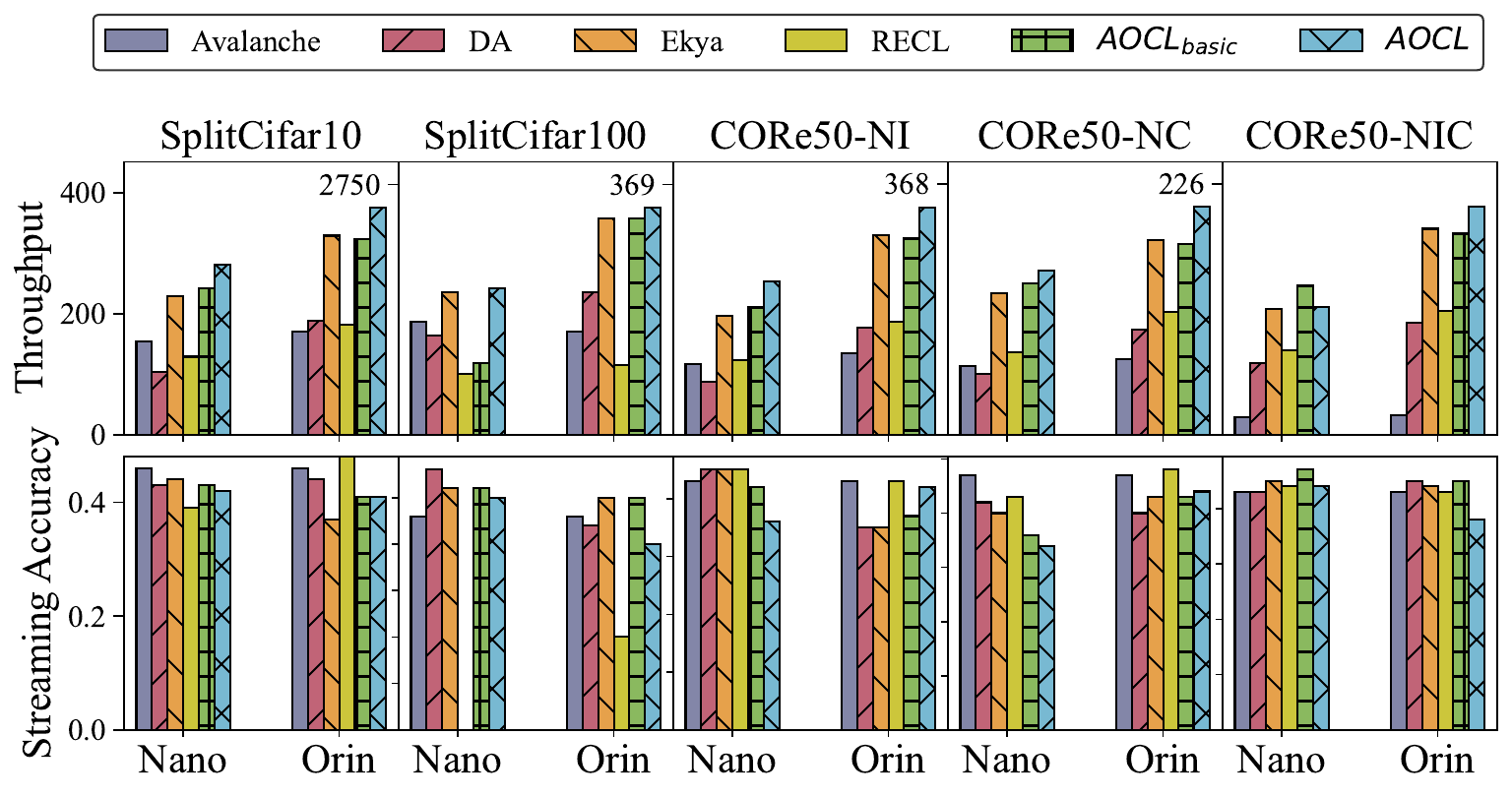}
    \caption{Overall effectiveness of \Approach{} using the ER algorithm evaluated on five benchmarks on ResNet-20 model.}
    \label{fig:overall_effectiveness_benchmark}
\end{figure}

\begin{figure}[!tbp]
    \centering
    \includegraphics[width=0.45\textwidth]{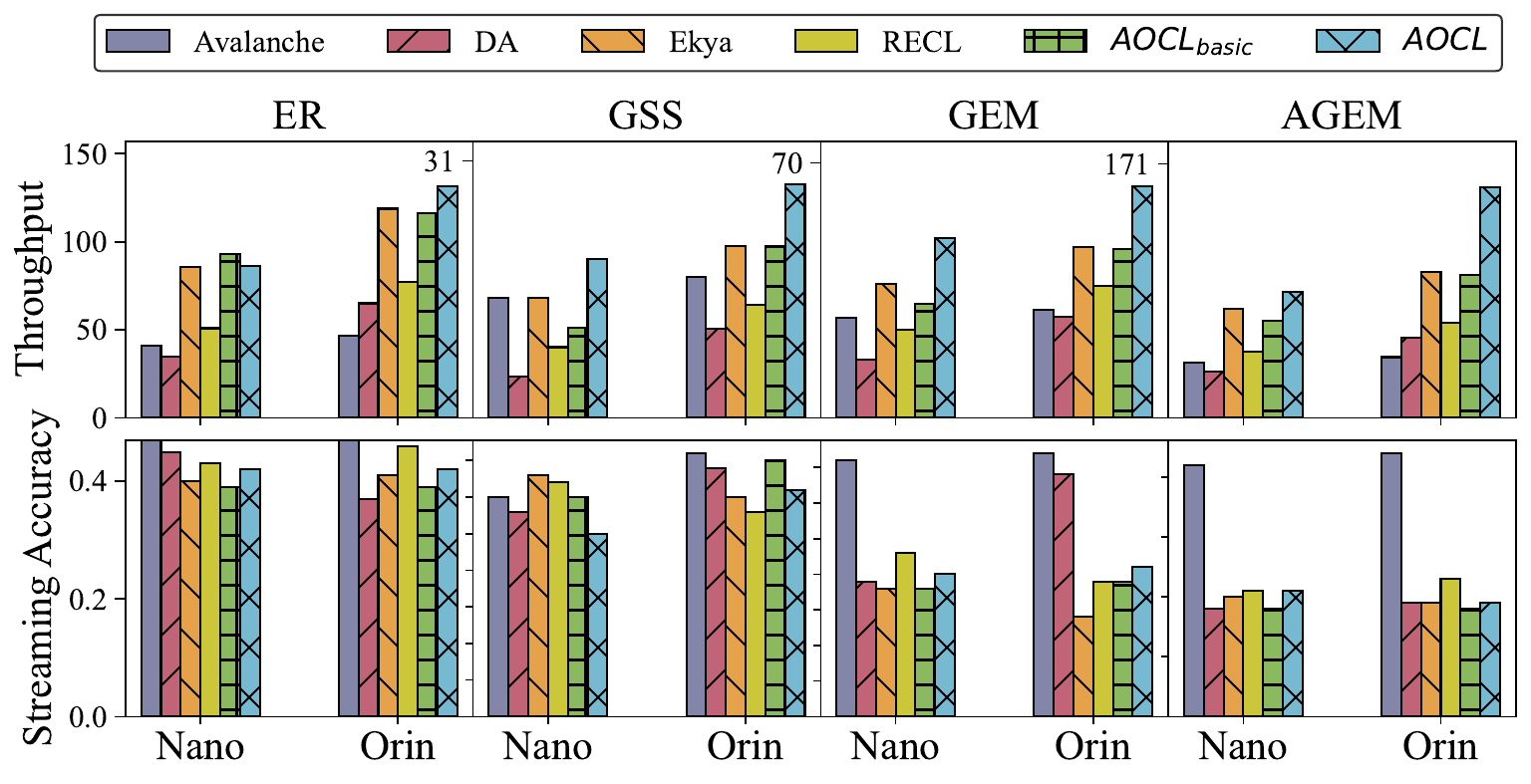}
    \caption{Overall effectiveness of  \Approach{} on four OCL algorithms on the CORe50-NC benchmark.}
    \label{fig:overall_effectiveness_algorithm}
\end{figure}

\subsection{Overall Effectiveness}
\label{sec:overall-effectiveness}

\noindent\textbf{Effectiveness Across Benchmarks.}
\label{sec:effectiveness_across_benchmark}
\new{Fig.~\ref{fig:overall_effectiveness_benchmark} compares performance with ResNet-20 across five benchmarks. On Nano and Orin, respectively, \Approach{} averages $4.57\times$ and $5.72\times$ Avalanche\textquotesingle s throughput, peaks at $7.18\times$ and $11.61\times$ on CORe50-NIC, and exceeds static \Approach{}$_{basic}$ by $18.1\%$ and $15.4\%$ on average. Streaming accuracy on SplitCIFAR10 is $0.42$ on Nano and $0.41$ on Orin, compared with Avalanche\textquotesingle s $0.46$; \Approach{} beats all concurrent baselines elsewhere. RECL fails on SplitCIFAR100/Nano from computational overhead.}

\noindent\textbf{Effectiveness Across Algorithms.}
\new{Fig.~\ref{fig:overall_effectiveness_algorithm} compares algorithms on CORe50-NC with ResNet-20. Relative to Avalanche, \Approach{} achieves $1.80\times$ and $2.29\times$ throughput for GEM and AGEM on Nano, and $1.65\times$ and $3.80\times$ for GSS and AGEM on Orin. Relative to \Approach{}$_{basic}$, the gains are $1.76\times$ for GSS and $1.58\times$ for GEM on Nano, and $12.9\%$ for ER and $61.5\%$ for AGEM on Orin. ER has the lowest cost, highest absolute throughput, and smallest relative gain; GEM and AGEM gain most from overlap. The strategy-level timing study in Sec.~\ref{subsec:eval_timing_model} quantifies the differences in training demand. Streaming accuracy matches or exceeds all concurrent baselines and approaches the Avalanche oracle, reaching $0.42$ versus $0.47$ with ER on Orin.}

\noindent\textbf{Effectiveness Across Deep Learning Models.} \label{sec:model_effectiveness} Fig.~\ref{fig:overall_effectiveness_model} compares ER on Orin across benchmarks. Columns within each panel show ResNet-50 (RN-50), ResNet-101 (RN-101), MobileNetV1 (M), and ViT-Tiny (V). The top row gives training throughput and the bottom row gives streaming accuracy. Crosses \new{at zero} mark out-of-memory failures. \Approach{} achieves $1.21\times$, $1.21\times$, $1.16\times$ and $1.20\times$ average QPS over the strongest concurrent baseline, losing $4.2$, $2.5$, $2.8$ and $1.4$ accuracy points to the best non-Avalanche method. \new{\Approach{} leads throughput in every reported cell under the configured batch caps $B_{max}=32$ or $16$. Larger backbones increase both inference and training demand; their timing feasibility is evaluated separately in Sec.~\ref{subsec:eval_timing_model}.} RECL and \Approach{}$_{basic}$ \new{deadlock on ResNet-101 because of a Python multiprocessing socket issue}, so only \Approach{} schedules the full $5.5$ to $170$\,MB model range.

\begin{figure*}[!tbp]
    \centering
    \includegraphics[width=\textwidth]{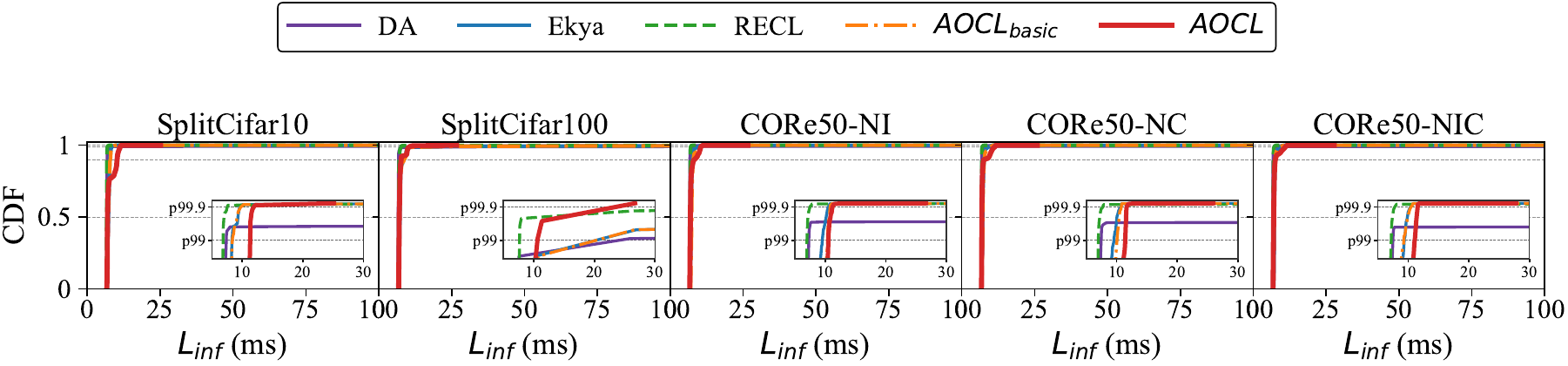}
    \caption{Per-frame inference latency on Jetson Orin during ER training with ResNet-20 across five benchmarks. CDFs are shown up to $100$\,ms. Dashed lines mark $p50$, $p90$, $p99$, and $p99.9$. Insets compare the four methods' upper tails at $5$--$30$\,ms (CDF $0.985$--$1.000$).}
    \label{fig:linf_cdf_planned}
\end{figure*}

\takeaway{Overall effectiveness}{\Approach{} consistently raises training throughput across benchmarks, algorithms, and platforms with competitive streaming accuracy.
}

\begin{table}[!tbp]
  \centering

  \caption{System features supported by the OCL runtimes. The columns distinguish concurrent execution, continuous inference, and multiple learning instances sharing one device.}
  \resizebox{0.45\textwidth}{!}{
    \begin{tabular}{cccccccc}
    \toprule
    \textbf{Baseline}  & \textbf{Concurrent Exc.} & \textbf{Strict Continuous Inf.} & \textbf{Multi-instance Exc.} \\
    \midrule
{Avalanche~\citep{avalanche1}}  &  \Circle &  \Circle &  \Circle \\
DA  &  \CIRCLE &  \Circle &  \Circle \\
Ekya~\citep{bhardwaj2022ekya} & \CIRCLE  & \LEFTcircle & \LEFTcircle   \\
RECL~\citep{khani2023recl} & \CIRCLE  & \LEFTcircle & \LEFTcircle  \\
\midrule
\Approach{}$_{basic}$ & \CIRCLE  & \LEFTcircle  & \CIRCLE    \\
\Approach{} & \CIRCLE  & \CIRCLE  & \CIRCLE    \\
    \bottomrule
    \end{tabular}\par
    }

  \label{tab:baselines}
\end{table}

\subsection{Empirical Tail Inference Latency Measurement}
\label{sec:tail_latency_cdf}

\leavevmode\new{\new{Under sustained ER training with ResNet-20 on Orin}, we collect $\ge10{,}000$ per-frame inference latencies $L_{inf}$, measured from request release to completion, per concurrent-method cell. Tab.~\ref{tab:linf_dmr} reports deadline-miss rate (DMR), the fraction of requests exceeding the chosen deadline, at $16$, $33$, and $100$\,ms. The first two approximate 60/30\,FPS frame budgets; $100$\,ms is a looser application tier. \Approach{} attains the lowest or tied-lowest DMR in 13 of 15 cells and stays below $0.5\%$ throughout. These are observed timing results; Sec.~\ref{sec:ablation_study} separates the effects of gating and the safeguard.}

\new{Fig.~\ref{fig:linf_cdf_planned} plots the cumulative distribution function (CDF) of $L_{inf}$:} DA's $p99.9$ exceeds \new{$845$\,ms, with a flat region near $\text{CDF}=0.99$}; RECL is tightest \new{at $p99$, reaching at most $7.66$\,ms} but sacrifices throughput\new{, as discussed in Sec.~\ref{sec:overall-effectiveness}}; \Approach{} is \new{competitive at $10.5$--$11.4$\,ms and tightest above $p99.9$, at $11.2$--$23.5$\,ms}, where others reach $100$\,ms.

\takeaway{Timing predictability}{\new{\Approach{} combines throughput gains with the lowest or tied-lowest measured DMR in 13 of 15 benchmark--deadline cells.}
}

\begin{table}[!tbp]
\centering
\caption{Deadline-miss rate (DMR) on Jetson Orin under ER with ResNet-20. Best results in bold.}
\label{tab:linf_dmr}
\resizebox{\columnwidth}{!}{\begin{tabular}{llrrr}
\hline
\textbf{Benchmark} & \textbf{Method} & \textbf{DMR @ $16$\,ms} & \textbf{DMR @ $33$\,ms} & \textbf{DMR @ $100$\,ms} \\
\hline
\multirow{5}{*}{SplitCIFAR10}  & DA                       & $0.63$\%          & $0.62$\%          & $0.62$\%          \\
              & Ekya                     & $\mathbf{0.04}$\% & $0.02$\%          & $0.02$\%          \\
              & RECL                     & $0.05$\%          & $0.03$\%          & $0.03$\%          \\
              & \Approach{}$_{basic}$    & $\mathbf{0.04}$\% & $0.02$\%          & $0.02$\%          \\
              & \Approach{}              & $0.05$\%          & $\mathbf{0.00}$\% & $\mathbf{0.00}$\% \\
\hline
\multirow{5}{*}{SplitCIFAR100} & DA                       & $1.43$\%          & $0.95$\%          & $0.95$\%          \\
              & Ekya                     & $1.43$\%          & $0.71$\%          & $0.71$\%          \\
              & RECL                     & $\mathbf{0.41}$\% & $0.20$\%          & $0.20$\%          \\
              & \Approach{}$_{basic}$    & $1.43$\%          & $0.71$\%          & $0.71$\%          \\
              & \Approach{}              & $0.48$\%          & $\mathbf{0.00}$\% & $\mathbf{0.00}$\% \\
\hline
\multirow{5}{*}{CORe50-NI}     & DA                       & $0.50$\%          & $0.50$\%          & $0.50$\%          \\
              & Ekya                     & $\mathbf{0.01}$\% & $0.01$\%          & $0.01$\%          \\
              & RECL                     & $0.02$\%          & $0.01$\%          & $0.01$\%          \\
              & \Approach{}$_{basic}$    & $\mathbf{0.01}$\% & $0.01$\%          & $0.01$\%          \\
              & \Approach{}              & $\mathbf{0.01}$\% & $\mathbf{0.00}$\% & $\mathbf{0.00}$\% \\
\hline
\multirow{5}{*}{CORe50-NC}     & DA                       & $0.52$\%          & $0.52$\%          & $0.52$\%          \\
              & Ekya                     & $\mathbf{0.01}$\% & $0.01$\%          & $0.01$\%          \\
              & RECL                     & $0.04$\%          & $0.03$\%          & $0.03$\%          \\
              & \Approach{}$_{basic}$    & $\mathbf{0.01}$\% & $0.01$\%          & $0.01$\%          \\
              & \Approach{}              & $\mathbf{0.01}$\% & $\mathbf{0.00}$\% & $\mathbf{0.00}$\% \\
\hline
\multirow{5}{*}{CORe50-NIC}    & DA                       & $0.64$\%          & $0.64$\%          & $0.64$\%          \\
              & Ekya                     & $\mathbf{0.01}$\% & $\mathbf{0.00}$\% & $\mathbf{0.00}$\% \\
              & RECL                     & $0.03$\%          & $0.02$\%          & $0.02$\%          \\
              & \Approach{}$_{basic}$    & $\mathbf{0.01}$\% & $\mathbf{0.00}$\% & $\mathbf{0.00}$\% \\
              & \Approach{}              & $\mathbf{0.01}$\% & $\mathbf{0.00}$\% & $\mathbf{0.00}$\% \\
\hline
\end{tabular}}
\end{table}

\new{\subsection{Validating the Timing Model on Hardware}
\label{subsec:eval_timing_model}

We assess execution order, fixed operating frequency, batch-dependent costs, and algorithm-specific demand on \new{AGX Orin in MAXN mode} and two Orin Nano configurations: the 15\,W baseline and a run configuration with unpinned CPU clocks, labeled Nano (unpinned) in tables. These are three configurations across two hardware platforms. The profiles cover ResNet-20\new{, as shown in Fig.~\ref{fig:e0_curves}} and larger $224{\times}224$-input backbones\new{, as shown in Tab.~\ref{tab:large_backbones}}. We obtain kernel durations from \texttt{nsys} and GPU clocks from sysfs. The resulting envelopes use measured maxima as candidate execution bounds.

\begin{figure*}[!tbp]
\centering
\includegraphics[width=\textwidth]{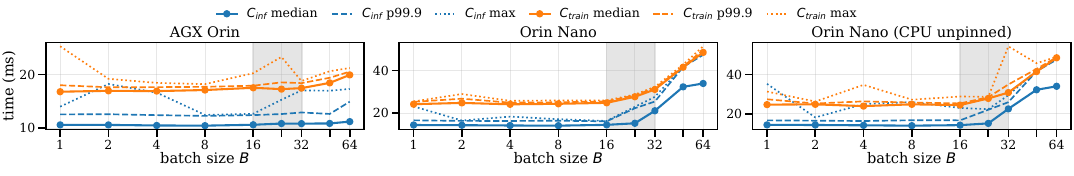}
\caption{\new{Inference and training times for ResNet-20 across batch sizes on three Jetson configurations. Each curve shows the median, 99.9th percentile, or maximum of 10,000 measurements at each batch size. The shaded region marks the training batches available to the controller. Inference batch size is set independently.}}
\label{fig:e0_curves}
\end{figure*}

\begin{table}[!tbp]
\centering
\color{newblue}
\caption{\new{Training-kernel blocking and inference response time for ResNet-20. The three response estimates use the same blocking cost with different inference-time statistics.}}
\label{tab:hw_blocking}
\renewcommand{\arraystretch}{1.15}
\setlength{\tabcolsep}{3pt}
\begin{tabular}{lrrrrrr}
\hline
 & \multicolumn{3}{c}{$C_{block}(B)$ (ms)} & \multicolumn{3}{c}{$R_{inf}(32)$ (ms)} \\
\textbf{Platform} & $16$ & $24$ & $32$ & med. & $p99.9$ & max \\
\hline
AGX Orin & $0.10$ & $0.13$ & $0.17$ & $10.8$ & $12.6$ & $12.8$ \\
Orin Nano & $0.35$ & $0.53$ & $0.68$ & $15.2$ & $16.8$ & $17.0$ \\
Nano (unpinned) & $0.35$ & $0.52$ & $0.68$ & $15.0$ & $17.4$ & $23.7$ \\
\hline
\end{tabular}
\end{table}

\begin{table}[!tbp]
\centering
\color{newblue}
\caption{\new{Power, temperature, and training throughput at different Jetson operating points. Energy per adapted sample accounts for the throughput achieved at each setting.}}
\label{tab:energy}
\renewcommand{\arraystretch}{1.15}
\setlength{\tabcolsep}{3pt}
\resizebox{\columnwidth}{!}{\begin{tabular}{llrrrrr}
\hline
\textbf{Platform} & \textbf{Setting} & \textbf{Clock (MHz)} & \textbf{Peak $^{\circ}$C} & \textbf{W} & \textbf{J/sample} & \textbf{QPS} \\
\hline
\multirow{4}{*}{AGX Orin} & GPU 1300\,MHz & $1300$--$1300$ & $54.7$ & $17.2$ & $0.054$ & $422$ \\
 & GPU 918\,MHz & $918$--$918$ & $53.8$ & $15.0$ & $0.049$ & $410$ \\
 & GPU 612\,MHz & $612$--$612$ & $52.7$ & $13.9$ & $0.046$ & $380$ \\
 & 60-min soak & $1300.5$--$1300.5$ & $69.7$ & $49.6$ & $0.549$ & $90$ \\
\hline
\multirow{2}{*}{Orin Nano} & 15\,W mode & $612$--$612$ & $52.5$ & $7.9$ & $0.036$ & $231$ \\
 & 25\,W mode & $918$--$918$ & $53.4$ & $8.1$ & $0.041$ & $238$ \\
\hline
\end{tabular}}
\end{table}

\begin{table*}[!tbp]
\centering
\color{newblue}
\caption{\new{Inference time for larger backbones as the inference batch grows. Parentheses give the largest observed time, and bold marks a decrease in the median. The last two columns identify training configurations that pass the timing screen at 30 requests per second for the indicated inference batch.}}
\label{tab:large_backbones}
\renewcommand{\arraystretch}{1.15}
\setlength{\tabcolsep}{3pt}
\resizebox{\textwidth}{!}{\begin{tabular}{llrrrrrrcc}
\hline
\textbf{Platform} & \textbf{Backbone} & $b_{inf}{=}1$ & $4$ & $8$ & $16$ & $24$ & $32$ & $b_{inf}{=}16$ & $b_{inf}{=}8$ \\
\hline
\multirow{3}{*}{AGX Orin} & ResNet-50 & $26.1$ ($32.4$) & $29.0$ ($37.4$) & $51.0$ ($72.4$) & $\mathbf{50.4}$ ($50.8$) & $66.7$ ($67.1$) & $101.3$ ($102.1$) & no & no \\
 & MobileNetV1 & $12.1$ ($18.9$) & $12.5$ ($16.4$) & $18.4$ ($28.6$) & $33.4$ ($55.0$) & $\mathbf{29.1}$ ($29.8$) & $35.5$ ($36.2$) & no & $B \in \{16, 24\}$ \\
 & EfficientNet-B0 & $36.0$ ($42.5$) & $36.9$ ($45.1$) & $\mathbf{32.8}$ ($47.1$) & $82.7$ ($125.4$) & $99.4$ ($162.6$) & $131.3$ ($215.9$) & no & no \\
\hline
\multirow{2}{*}{Nano (unpinned)} & ResNet-50 & $52.3$ ($65.3$) & $91.6$ ($142.5$) & $\mathbf{89.2}$ ($90.7$) & $167.3$ ($169.2$) & $232.3$ ($233.0$) & $306.7$ ($309.8$) & no & no \\
 & MobileNetV1 & $18.1$ ($23.0$) & $36.2$ ($55.4$) & $\mathbf{32.1}$ ($76.3$) & $60.4$ ($61.6$) & $88.7$ ($90.1$) & $117.9$ ($120.1$) & no & no \\
\hline
\end{tabular}}
\end{table*}

\noindent\textbf{Execution order and blocking.} None of the $12{,}362$ kernels in the full-runtime Orin trace overlap, consistent with H1. Tab.~\ref{tab:hw_blocking} takes $C_{block}(B)$ from the longest training kernel in each per-batch \texttt{nsys} trace. It stays below $5\%$ of $C_{inf}(b_{inf})$ and varies by less than $0.4$\,ms for $B\in[16,32]$. At $B=32$, we add this blocking time to the median, $p99.9$, or maximum inference time at $b_{inf}=16$ to obtain the three reported response times. H2 additionally requires bounded cross-process dispatch and continuous inference eligibility.

\noindent\textbf{Fixed frequency and energy.} Tab.~\ref{tab:energy} records GPU clock ranges, peak junction temperature, module power, energy per adapted sample, and training throughput over ten-minute ER runs with ResNet-20 on CORe50-NC. In the hour-long ResNet-50 soak, a training step at $B=16$ alternates with an inference batch on $224{\times}224$ inputs. We sample the board at $1$\,Hz. All sampled GPU clocks matched their configured values. Nano\textquotesingle s 25\,W mode raises throughput by $3\%$ and energy per sample by $14\%$. On Orin, reducing the GPU clock from $1300$ to $612$\,MHz lowers energy per sample by about $15\%$ and throughput by $10\%$.

\noindent\textbf{Batch dependence.} Fig.~\ref{fig:e0_curves} profiles ResNet-20 inference and plain SGD at each batch size, including the controller's training range $B\in[16,32]$. ResNet-20 medians are nearly flat over small inference batches, while larger backbones show local decreases. Strategy-timed ER maxima on Orin are $55.9$, $20.5$, and $55.9$\,ms at training batches $16$, $24$, and $32$, respectively. Eq.~(\ref{eq:window_bound_max}) therefore evaluates every candidate batch.

\noindent\textbf{Statistic.} The timing envelopes use observed maxima. Isolated operating-system spikes affect the Orin maximum; the Orin Nano configuration with unpinned CPU clocks has a wider maximum-to-$p99.9$ gap\new{, as shown in Tab.~\ref{tab:hw_blocking}}. The certificate is conditional on these observations bounding future demand and on H2.

\noindent\textbf{Probabilistic timing assessment.} Tab.~\ref{tab:mbpta} counts admitted ResNet-20 inference and training cells and rejections by the Ljung--Box independence test (LB) and the two-sample KS distribution comparison test. Both use significance level $0.05$ and blocks of $50$ observations ($25$ after decimation). Each blocking-time cell has only one \texttt{nsys} value, so it is excluded. All baseline cells fail the independence test. Decimation admits one Nano cell, and testing $40$ fresh processes per batch admits none ($p\le10^{-6}$ in the restart tests). In Fig.~\ref{fig:restarts}, each round starts a fresh process per batch size. Orin's first round after idling is $11$--$43\%$ slower. At batch $32$, Nano process medians cluster at $14.4$--$15.3$ and $18.9$--$23.0$\,ms. Characterization must therefore span processes, start-up conditions, and operating states before fitting an extreme-value theory (EVT) model.

\begin{table}[!tbp]
\centering
\color{newblue}
\caption{\new{Tests for admitting ResNet-20 timing samples to probabilistic analysis. The rows compare baseline traces, decimated traces, and traces collected across process restarts.}}
\label{tab:mbpta}
\renewcommand{\arraystretch}{1.15}
\setlength{\tabcolsep}{3pt}
\resizebox{\columnwidth}{!}{\begin{tabular}{lrrrrrr}
\hline
 & \multicolumn{3}{c}{\textbf{AGX Orin}} & \multicolumn{3}{c}{\textbf{Orin Nano}} \\
\textbf{Series} & adm. & LB rej. & KS rej. & adm. & LB rej. & KS rej. \\
\hline
E0, all samples ($9$ batch sizes) & $0/18$ & $18$ & $14$ & $0/18$ & $18$ & $11$ \\
E0, every $20$th sample & $0/18$ & $16$ & $10$ & $1/18$ & $17$ & $9$ \\
$40$ restarts, every $20$th ($B \in \{16,24,32\}$) & $0/6$ & $6$ & $4$ & $0/6$ & $6$ & $4$ \\
\hline
\end{tabular}}
\end{table}

\begin{figure}[!tbp]
\centering
\includegraphics[width=\columnwidth]{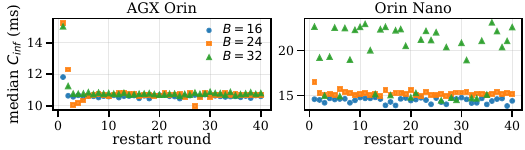}
\caption{\new{Median inference time for ResNet-20 over 40 process restarts. Orin shows a slower first round, while Nano separates into two groups at batch size 32.}}
\label{fig:restarts}
\end{figure}

\noindent\textbf{Algorithm-specific training cost.} Tab.~\ref{tab:strategy_ctrain} gives median step times after two warm-up experiences with each ResNet-20 Avalanche strategy. We use their measured maxima and $b_{inf}=16$ to compute $T_{\text{feas}}$ from Eq.~(\ref{eq:tmin}). The plain SGD step from Fig.~\ref{fig:e0_curves} approximates ER on Orin but underestimates GEM by about $4\times$ and GSS by about $50\times$. For GSS, $T_{\text{feas}}$ is $1.52$, $1.74$, and $1.98$\,s at $B = 16$, $24$, $32$, so only five, three, and one of the eleven intervals in $[1, 2]$\,s are backlog-free, against all eleven under the plain step.

\noindent\textbf{Scope of the measured envelope.} Tab.~\ref{tab:large_backbones} uses $2{,}000$ measurements per cell on $224{\times}224$ inputs to screen training batches in $[16,32]$ at a $33.3$\,ms period and deadline. At $b_{inf}=16$, all three larger backbones exceed the $30$-request/s service budget even with a $100$\,ms deadline. Smaller inference batches admit MobileNetV1 on Orin at $b_{inf}=4$ across the profiled training batches, and at $b_{inf}=8$ for $B\in\{16,24\}$.

\begin{table}[!tbp]
\centering
\color{newblue}
\caption{\new{Training cost by OCL algorithm on ResNet-20. Median step times are paired with the shortest feasible update intervals derived from the observed maxima.}}
\label{tab:strategy_ctrain}
\renewcommand{\arraystretch}{1.15}
\resizebox{\columnwidth}{!}{\begin{tabular}{llrrrrr}
\hline
 & & \multicolumn{3}{c}{\textbf{Median training time (ms)}} & \multicolumn{2}{c}{\textbf{$T_{\text{feas}}$ (s)}} \\
\textbf{Platform} & \textbf{Alg.} & $B{=}16$ & $24$ & $32$ & $B{=}16$ & $32$ \\
\hline
\multirow{5}{*}{AGX Orin} & Plain & $17.5$ & $17.3$ & $17.5$ & $0.03$ & $0.03$ \\
 & ER & $18.1$ & $19.3$ & $21.1$ & $0.09$ & $0.09$ \\
 & AGEM & $43.5$ & $43.7$ & $44.0$ & $0.14$ & $0.14$ \\
 & GEM & $72.2$ & $67.6$ & $83.8$ & $0.16$ & $0.17$ \\
 & GSS & $933$ & $1073$ & $1219$ & $1.52$ & $1.98$ \\
\hline
\multirow{3}{*}{Orin Nano} & Plain & $24.8$ & $27.7$ & $31.1$ & $0.05$ & $0.06$ \\
 & ER & $32.9$ & $42.2$ & $49.4$ & $0.16$ & $0.16$ \\
 & AGEM & $64.9$ & $67.3$ & $71.2$ & $0.24$ & $0.26$ \\
\hline
\end{tabular}}
\end{table}

\begin{table}[!tbp]
\centering
\color{newblue}
\caption{\new{Largest admissible inference burst at each deadline with experience replay. The mean arrival rate stays fixed at 30 requests per second across all three Jetson configurations.}}
\label{tab:burst_frontier}
\renewcommand{\arraystretch}{1}
\begin{tabular}{lrrr}
\hline
\textbf{Platform} & $D_{inf}{=}33.3$\,ms & $50$\,ms & $100$\,ms \\
\hline
AGX Orin & $2$ & $3$ & $7$ \\
Orin Nano & $2$ & $3$ & $6$ \\
Nano (unpinned) & $1$ & $2$ & $4$ \\
\hline
\end{tabular}
\end{table}

\begin{figure*}[!tbp]
\centering
\includegraphics[width=\textwidth]{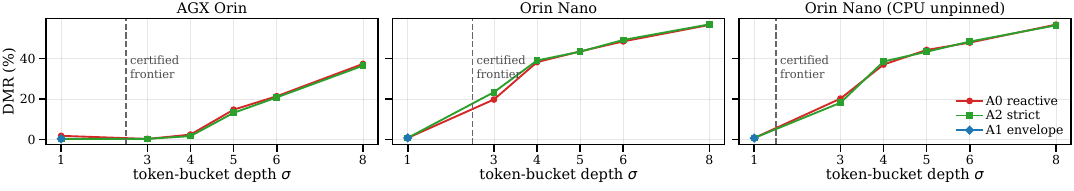}
\caption{\new{Deadline-miss rates for three controller policies as the inference stream becomes burstier at the same mean arrival rate. The dashed line marks the largest burst admitted by the timing screen on each Jetson configuration. The envelope-based controller runs only where the screen admits a configuration.}}
\label{fig:e2_dmr}
\end{figure*}

\noindent\textbf{Burst frontiers.} Tab.~\ref{tab:burst_frontier} gives the largest token-bucket burst for which Prop.~\ref{prop:burst_feasible} admits a configuration. We use strategy-timed ER costs for ResNet-20 at $30$ requests/s, $b_{inf}=16$, $B\in[16,32]$, and $T\in[1,2]$\,s. At $16$\,ms, only AGX Orin admits a configuration, and only for periodic arrivals.

Consider a sensor stream with a token-bucket contract of $30$ requests/s and a burst allowance of two. After an idle interval, two requests may arrive together. At a $33.3$\,ms deadline, Tab.~\ref{tab:burst_frontier} admits a configuration for this stream on AGX Orin and the baseline Nano. With unpinned CPU clocks, the Nano admits a burst allowance of one at that deadline, but admits the pair at $50$\,ms. Each result assumes continuous inference service and execution times bounded by the measured maxima.

\takeaway{Assumptions on hardware}{The traces support sequential execution at fixed GPU frequencies. Batch-by-batch profiling, algorithm-specific costs, and cross-process characterization define the measured envelope. A timing certificate additionally requires the H2 service contract and a specified arrival curve.
}
}
\new{\subsection{Timing Robustness across Workload Contexts}
\label{subsec:eval_bursts}
\label{subsec:eval_deadlines}
\label{subsec:eval_multitask}

\noindent\textbf{Controller Arms under Bursty Arrivals.} Fig.~\ref{fig:e2_dmr} and Tab.~\ref{tab:e2} compare the reactive controller (A0, Alg.~\ref{alg:main_method}), an envelope guard that admits a step only into $\mathcal{S}_{safe}$ (A1), and a controller fixed at $B_{min}$ (A2). We run ER with ResNet-20 on CORe50-NC to training completion once per cell, at a $33.3$\,ms deadline and $30$ requests/s. For $n_{burst}\ge2$, half the requests arrive in bursts of size $n_{burst}$ and the rest periodically, giving token-bucket depth $\sigma=n_{burst}+1$. Response time includes queueing. The dashed line marks the largest certified burst from Tab.~\ref{tab:burst_frontier}. Among the tested depths, A1 admits a configuration only for periodic arrivals ($\sigma=1$).

\noindent\textbf{Beyond the frontier.} At tested burst depths $\sigma\ge3$, the reactive A0 and minimum-batch A2 miss rates differ by under four percentage points\new{, as shown in Tab.~\ref{tab:e2}}, despite up to $169$ safeguard activations per run. Burst queueing contributes $\sigma C_{inf}(b_{inf})$ to the delay bound, whereas the profiled training-kernel term stays below $0.7$\,ms. Orin has small miss rates at $\sigma=3$ and $1.6$--$15\%$ at $\sigma=4,5$; both Nano configurations exhibit larger increases. The higher maxima in the configuration with unpinned CPU clocks yield a smaller conditional envelope. Exceeding the envelope indicates that the sufficient test is inconclusive; measured misses characterize the tested runtime.

\noindent\textbf{Inside the frontier.} For periodic arrivals in Tab.~\ref{tab:e2}, A1 misses $0.27\%$, $0.77\%$, and $0.66\%$ of deadlines on Orin, Nano, and Nano with unpinned CPU clocks, respectively. Training throughput in A0/A1/A2 order is $342/397/386$ samples/s on Orin, $220/214/210$ on Nano, and $221/223/215$ on unpinned Nano. On both Nano configurations the three arms have similar miss rates. Orin's initial A0 miss rate was $1.76\%$. Tab.~\ref{tab:e2_reps} repeats each Orin arm in three interleaved runs at $b_{inf}=16$. All three arms miss $0.25$--$0.28\%$ of deadlines, with A2 slowest.

\noindent\textbf{WCET margin.} For A1 on that workload, Tab.~\ref{tab:e2_reps} uses a $16$\,ms deadline. We multiply each execution bound by $\kappa\ge1$ and run each admitted setting once. Throughput and miss rate remain similar through $\kappa=1.25$, while $\kappa=1.5$ leaves the envelope empty.

\begin{table}[!tbp]
\centering
\color{newblue}
\caption{\new{Deadline-miss rates for reactive and minimum-batch control at a fixed mean arrival rate. Columns range from periodic releases to increasingly bursty arrivals.}}
\label{tab:e2}
\renewcommand{\arraystretch}{1.15}
\setlength{\tabcolsep}{3pt}
\begin{tabular}{llrrrrrr}
\hline
 & $\sigma$ & $1$ & $3$ & $4$ & $5$ & $6$ & $8$ \\
\hline
\multirow{2}{*}{Orin} & A0 reactive & $1.76$ & $0.25$ & $2.37$ & $14.7$ & $21.4$ & $37.3$ \\
 & A2 strict & $0.28$ & $0.25$ & $1.63$ & $13.1$ & $20.8$ & $36.5$ \\
\hline
\multirow{2}{*}{Nano} & A0 reactive & $0.72$ & $19.7$ & $38.2$ & $43.5$ & $48.5$ & $56.6$ \\
 & A2 strict & $0.75$ & $23.4$ & $39.1$ & $43.4$ & $49.2$ & $56.9$ \\
\hline
\multirow{2}{*}{\shortstack[l]{Nano\\(unpinned)}} & A0 reactive & $0.69$ & $20.2$ & $37.0$ & $44.3$ & $47.9$ & $56.8$ \\
 & A2 strict & $0.70$ & $18.1$ & $38.5$ & $43.4$ & $48.4$ & $56.4$ \\
\hline
\end{tabular}
\end{table}

\begin{table}[!tbp]
\centering
\color{newblue}
\caption{\new{Controller trials on AGX Orin. Upper rows repeat the periodic workload. Lower rows test larger execution-time margins for the envelope-based controller.}}
\label{tab:e2_reps}
\renewcommand{\arraystretch}{1.15}
\setlength{\tabcolsep}{3pt}
\resizebox{\columnwidth}{!}{\begin{tabular}{lllr}
\hline
\textbf{Arm} & \textbf{DMR (\%)} & \textbf{Training QPS} & \textbf{mean} \\
\hline
A0 reactive & $0.26$, $0.26$, $0.27$ & $412$, $420$, $397$ & $410$ \\
A1 envelope & $0.27$, $0.25$, $0.28$ & $400$, $426$, $406$ & $411$ \\
A2 strict & $0.28$, $0.26$, $0.27$ & $384$, $384$, $401$ & $390$ \\
\hline
$\kappa$ & \textbf{DMR (\%)} & \textbf{Certified $B$} & \textbf{QPS} \\
\hline
$1.0$ / $1.05$ / $1.1$ & $0.30$ / $0.29$ / $0.29$ & $\{16, 24, 32\}$ & $408$ / $402$ / $396$ \\
$1.25$ & $0.28$ & $\{16, 24\}$ & $412$ \\
\hline
\end{tabular}}
\end{table}
}

\begin{table}[!tbp]
\centering
\color{newblue}
\caption{\new{Controller behavior across three deadline changes. The table separates misses immediately after each switch from the steady-state miss rate and training throughput.}}
\label{tab:deadlines}
\renewcommand{\arraystretch}{1.15}
\setlength{\tabcolsep}{4pt}
\begin{tabular}{llcrr}
\hline
 & \textbf{Arm} & \textbf{Window} & \textbf{Steady} & \textbf{QPS} \\
 & & \textbf{misses} & \textbf{DMR} & \\
\hline
\multirow{2}{*}{Orin} & D0 deadline only & $0/0/0$ & $0.30\%$ & $422$ \\
 & D1 context-aware & $0/0/0$ & $0.27\%$ & $425$ \\
\hline
\multirow{2}{*}{Nano} & D0 deadline only & $0/0/0$ & $0.72\%$ & $216$ \\
 & D1 context-aware & $0/0/0$ & $0.68\%$ & $213$ \\
\hline
\multicolumn{5}{l}{\footnotesize $^{\dagger}$Run with envelopes synthesized before the fixed-$b_{inf}$ model.}
\end{tabular}
\end{table}

\new{\noindent\textbf{Deadline Changes at Runtime.} For ER with ResNet-20 on CORe50-NC and periodic arrivals at $30$ requests/s, Tab.~\ref{tab:deadlines} tightens the initial $33.3$\,ms deadline at $90$\,s (to $13.5$\,ms on Orin and $20$\,ms on Nano), relaxes it to $100$\,ms at $180$\,s, and restores $33.3$\,ms at $270$\,s. D0 updates the monitored deadline. D1 also selects the target-context envelope, which admits a configuration at each of the three switches on both boards. We count misses for $3$\,s after each change. This observation window is distinct from the actuation bound in Sec.~\ref{subsec:mode_change}.

\noindent\textbf{Observed deadline transitions.} For fixed $b_{inf}$, the profiled $R_{inf}(B)$ varies across batches through $C_{block}(B)$, a range below $0.4$\,ms in these traces. All three tested Orin deadline changes retain its operating configuration and incur zero transition-window misses; the earlier Nano envelope changes configuration once\new{, as shown in Tab.~\ref{tab:deadlines}}. A deadline crossing a configuration\textquotesingle s bound can require reconfiguration, as can a change in burst or sustained arrival rate.
}

\new{\noindent\textbf{Multiple OCL Instances.} Let $n$ be the number of co-located OCL instances. We profile ResNet-20 on Orin with $n-1$ other complete instances active. Denote the measured response statistic by $R_{inf}^{(n)}(B)$. For identical isolated execution demands, the aggregate demand estimate is $U_n(B,T)=n[C_{inf}(b_{inf})/P_{inf}+C_{train}(B)/T]$. This is a load screen; per-instance certification additionally requires a service bound under cross-process interference.

\noindent\textbf{Scaling with co-located instances.} Tab.~\ref{tab:multitask} compares measured and estimated response times at $B=b_{inf}=16$. The estimate adds one isolated inference cost per extra instance, giving values $1.2$--$1.9\times$ the measurements for co-runners. Ratios divide measurements by estimates. Four instances reach $40.5$\,ms. The last columns count how many of three candidates pass each deadline screen. At $33.3$\,ms, all pass for up to two instances, but from three instances the estimated aggregate demand exceeds capacity. At $16$\,ms, only a single instance admits any configuration. The longest observed training kernel across $B\in[16,32]$ also grows with the number of instances, motivating a separate service characterization for each $n$.

\begin{table}[!tbp]
\centering
\color{newblue}
\caption{\new{Inference response time and blocking with co-located learners on AGX Orin. The admission counts show how many profiled configurations pass each deadline screen.}}
\label{tab:multitask}
\renewcommand{\arraystretch}{1.15}
\setlength{\tabcolsep}{3pt}
\begin{tabular}{rrrrrcc}
\hline
 & \multicolumn{3}{c}{$R_{inf}^{(n)}(16)$ (ms)} & \textbf{Max} & \multicolumn{2}{c}{\textbf{adm.}} \\
$n$ & meas. & naive & ratio & $C_{block}$ & $16$\,ms & $33.3$\,ms \\
\hline
$1$ & $12.6$ & $12.6$ & $1.00$ & $0.17$ & $3$ & $3$ \\
$2$ & $17.0$ & $25.2$ & $0.67$ & $2.88$ & $0$ & $3$ \\
$3$ & $20.1$ & $37.7$ & $0.53$ & $6.25$ & $0$ & $0$ \\
$4$ & $40.5$ & $50.2$ & $0.81$ & $10.68$ & $0$ & $0$ \\
\hline
\end{tabular}
\end{table}
}

\new{\subsection{Utility Signals and Controller Parameters}
\label{subsec:eval_labelfree}
\label{subsec:eval_steppolicy}
\label{subsec:eval_bo}

\noindent\textbf{Operating Without Labels.} On Orin Nano and AGX Orin we replace UAM's \new{labelled accuracy term in Eq.~\ref{eq:uam}} with label-free signals: max-softmax confidence, prediction entropy, \new{a latency-only controller with $\omega=0$}, and agreement with an on-device golden reference, an ImageNet-pretrained ResNet-50 \new{fine-tuned on CORe50-NC to $87.4\%$ test accuracy and queried on a fraction $q_{ref}$ of batches}. Tab.~\ref{tab:labelfree} reports one ER run per arm with ResNet-20 on CORe50-NC. Agreement is the fraction of ticks at which the surrogate and labelled oracle move UAM in the same direction. The active column restricts this comparison to ticks where either signal moves.

\noindent\textbf{Decision agreement.} Confidence and entropy agree on $19$--$25\%$ of all ticks and $7$--$11\%$ of active ticks. Golden-reference agreement rises to $21$--$26\%$ at larger query fractions $q_{ref}$. The latency-only arm has zero active-tick agreement and $15$--$17\%$ overall agreement.

\begin{table}[!tbp]
\centering
\color{newblue}
\caption{\new{Label-free utility signals compared with the labelled controller. Agreement is measured over all controller ticks and over ticks when at least one signal changes.}}
\label{tab:labelfree}
\renewcommand{\arraystretch}{1.15}
\setlength{\tabcolsep}{3pt}
\begin{tabular}{llrrrr}
\hline
 & \textbf{Signal} & \textbf{Agr.} & \textbf{Active} & \textbf{SA} & \textbf{QPS} \\
\hline
\multirow{7}{*}{Nano} & labelled (oracle) & $1.00$ & $1.00$ & $0.286$ & $237$ \\
 & max-softmax & $0.21$ & $0.07$ & $0.189$ & $206$ \\
 & entropy & $0.25$ & $0.11$ & $0.186$ & $208$ \\
 & latency-only & $0.17$ & $0.00$ & $0.287$ & $222$ \\
 & golden, $q_{ref} = 0.01$ & $0.14$ & $0.05$ & $0.255$ & $210$ \\
 & golden, $q_{ref} = 0.05$ & $0.21$ & $0.10$ & $0.203$ & $199$ \\
 & golden, $q_{ref} = 0.10$ & $0.23$ & $0.09$ & $0.205$ & $203$ \\
\hline
\multirow{7}{*}{Orin} & labelled (oracle) & $1.00$ & $1.00$ & $0.338$ & $428$ \\
 & max-softmax & $0.19$ & $0.07$ & $0.331$ & $363$ \\
 & entropy & $0.21$ & $0.08$ & $0.341$ & $365$ \\
 & latency-only & $0.15$ & $0.00$ & $0.335$ & $357$ \\
 & golden, $q_{ref} = 0.01$ & $0.12$ & $0.04$ & $0.350$ & $350$ \\
 & golden, $q_{ref} = 0.05$ & $0.22$ & $0.07$ & $0.308$ & $353$ \\
 & golden, $q_{ref} = 0.10$ & $0.26$ & $0.13$ & $0.295$ & $341$ \\
\hline
\end{tabular}
\end{table}
}

\new{\noindent\textbf{Step Policy under Distribution Shift.} Tab.~\ref{tab:steppolicy} compares the sign-only update, a four-level step based on $|\Delta\text{UAM}|$, and proportional steps with $g_{prop}\in\{2,5,10\}$. Each ER run uses ResNet-20 on Orin Nano with about $50$ disturbances at CORe50-NIC experience boundaries. Settling is the mean number of controller ticks until the prior configuration recurs, with the range across runs in parentheses. Excursion is the worst relative change in $B$ plus that in $T$ within a run. Unreturned counts the fraction of disturbances with no return before the run ends.

\noindent\textbf{Response to distribution shifts.} Only one effect is consistent\new{, as shown in Tab.~\ref{tab:steppolicy}}: in all three $g_{prop} = 2$ runs the proportional step keeps the excursion about $2.5\times$ smaller than sign-only, while bucketed and $g_{prop} = 5$ vary widely. Settling time, throughput, and accuracy overlap; for $27$--$82\%$ of disturbances, return is unobserved within the run, because the preferred operating point itself moves after a shift, so settling is computed over those that return. Clipping and quantization retain the finite-state recurrence bound for these policies; the logarithmic sweep bounds require the multiplicative constant-sign updates of Prop.~\ref{prop:convergence_rate}.

\begin{table}[!tbp]
\centering
\color{newblue}
\caption{\new{Controller recovery after distribution shifts on Orin Nano. We report time to return, the largest excursion, and the fraction with no observed return.}}
\label{tab:steppolicy}
\renewcommand{\arraystretch}{1.15}
\setlength{\tabcolsep}{2.5pt}
\resizebox{\columnwidth}{!}{\begin{tabular}{lrcccrr}
\hline
\textbf{Policy} & \textbf{Runs} & \textbf{Settling} & \textbf{Excursion} & \textbf{Unreturned} & \textbf{QPS} & \textbf{SA} \\
\hline
sign-only & $3$ & $31$ ($25$--$38$) & $7.4$--$10.0$ & $27$--$49\%$ & $144$ & $0.30$ \\
bucketed & $3$ & $33$ ($29$--$35$) & $3.3$--$10.0$ & $29$--$43\%$ & $132$ & $0.30$ \\
proportional, $g_{prop}{=}2$ & $3$ & $31$ ($27$--$39$) & $3.2$--$4.1$ & $44$--$58\%$ & $137$ & $0.27$ \\
proportional, $g_{prop}{=}5$ & $4$ & $40$ ($32$--$48$) & $3.0$--$10.0$ & $49$--$73\%$ & $140$ & $0.27$ \\
proportional, $g_{prop}{=}10$ & $1$ & $24$ & $10.0$ & $82\%$ & $134$ & $0.27$ \\
\hline
\end{tabular}}
\end{table}
}

\new{\noindent\textbf{Joint Search around the Default Weights.} \Approach{} \new{uses $\omega=\gamma=\eta=0.5$ by default}. We jointly search these parameters using Bayesian optimization with expected improvement (BO-EI) on Orin and Sobol sampling on Orin Nano with unpinned CPU clocks, with $20$ full ER runs on ResNet-20 per cell, including the default (Tab.~\ref{tab:bo_regret}).

\noindent\textbf{Default-setting gaps.} Across the tested settings, the selected configurations differ from the default by at most $28$\,QPS and $0.04$ in absolute streaming accuracy (Tab.~\ref{tab:bo_regret}). A negative gap favors the default.

\begin{table}[!tbp]
\centering
\color{newblue}
\caption{\new{Joint parameter search on AGX Orin and Orin Nano. The gaps compare each selected setting with the default in training throughput and streaming accuracy.}}
\label{tab:bo_regret}
\renewcommand{\arraystretch}{1.15}
\setlength{\tabcolsep}{3pt}
\resizebox{\columnwidth}{!}{\begin{tabular}{llcrrc}
\hline
\textbf{Benchmark} & \textbf{Platform} & \textbf{Search} & \textbf{QPS gap} & \textbf{SA gap} & \textbf{Best $(\omega, \gamma, \eta)$} \\
\hline
SplitCIFAR10 & AGX Orin & BO-EI & $19.7$ & $0.039$ & $(0.47, 0.37, 0.96)$ \\
CORe50-NI & AGX Orin & BO-EI & $27.9$ & $0.000$ & $(0.87, 1.00, 0.83)$ \\
CORe50-NC & Nano (unpinned) & Sobol & $10.6$ & $0.012$ & $(0.67, 0.48, 0.38)$ \\
SplitCIFAR10 & Nano (unpinned) & Sobol & $8.2$ & $-0.010$ & $(0.29, 0.86, 0.42)$ \\
\hline
\end{tabular}}
\end{table}
}
\begin{table}[!tbp]
\centering
\caption{Ablation study results of training throughput [QPS] and streaming accuracy. Best results are in bold.}
\resizebox{0.47\textwidth}{!}{
\begin{tabular}{l|cccc}
\toprule
Benchmark & \Approach{}$_{basic}$ & TA & AA & \Approach{} \\
\midrule
SplitCIFAR10  & 322.58/0.41 & 326.80/0.42 & 324.68/\textbf{0.43} & \textbf{375.94}/0.41 \\
SplitCIFAR100  & 2380.95/0.25 & 2500.00/0.26 & 2500.00/\textbf{0.28} & \textbf{2500.00}/0.20 \\
CORe50-NI  & 289.61/0.37 & 296.78/0.37 & 295.33/0.35 & \textbf{336.16}/\textbf{0.42} \\
CORe50-NC  & 280.94/0.43 & 272.51/0.43 & 278.09/0.43 & \textbf{334.08}/\textbf{0.44} \\
CORe50-NIC  & 181.95/{0.45} & 198.68/0.44 & 181.40/\textbf{0.45} & \textbf{205.70}/0.38 \\
\bottomrule
\end{tabular}
}
\label{tab:ablation}
\end{table}

\new{\subsection{Ablation and Runtime Overhead}
\label{sec:ablation_study}
\label{sec:system_overhead}}

\new{\noindent\textbf{Component-level ablation.}} We ablate each \Approach{} component with ER on five benchmarks\new{, as shown in Tab.~\ref{tab:ablation}}. \Approach{}$_{\text{basic}}$ is moderate on both axes; TA trades modest accuracy for throughput, whereas AA is most accurate on three of five benchmarks but slower. \new{Full \Approach{} has the best or tied-best throughput in every cell; its accuracy gap to the best ablation ranges from $0$ to $0.08$.}
\new{\Approach{}$_{basic}$ provides the concurrency baseline. TA, AA, and the full controller expose different accuracy--throughput trade-offs; the following knob-level ablation measures their timing effects.}

\new{\noindent\textbf{Knob-level ablation.} We disable individual mechanisms in the reactive controller for ER with ResNet-20 on CORe50-NC at a $33.3$\,ms deadline (Tab.~\ref{tab:knob_ablation}). Two effects recur across one Orin round and two Nano rounds with unpinned CPU clocks. Freezing TA/AA mode switching, which is what suspends inference, removes nearly every miss and doubles inference batches served, at $0$ to $4\%$ of throughput but $0.7$ to $5.1$ accuracy points. Disabling the safeguard raises throughput by $16$ to $30\%$ with miss-rate changes of $0.03$--$0.15$ percentage points across the three rounds. Batch control changes the profiled $C_{block}$ term, while mode switching controls inference eligibility. Batch, interval, and envelope knobs each change throughput by at most $6\%$, within the spread of Tab.~\ref{tab:e2_reps}.

\begin{table*}[t]
\centering
\caption{Robotic case studies on Jetson Orin. Training throughput (QPS) is measured in samples per second. Streaming accuracy (SA) is reported as a fraction.}
\label{tab:case_platforms}
\footnotesize
\begin{tabular*}{\textwidth}{@{\extracolsep{\fill}}l*{6}{rr}@{}}
\toprule
Stream change & \multicolumn{2}{c}{Avalanche} & \multicolumn{2}{c}{DA} & \multicolumn{2}{c}{Ekya} & \multicolumn{2}{c}{RECL} & \multicolumn{2}{c}{\Approach{}$_{basic}$} & \multicolumn{2}{c}{\Approach{}} \\
\cmidrule(lr){2-3}\cmidrule(lr){4-5}\cmidrule(lr){6-7}\cmidrule(lr){8-9}\cmidrule(lr){10-11}\cmidrule(lr){12-13}
 & QPS & SA & QPS & SA & QPS & SA & QPS & SA & QPS & SA & QPS & SA \\
\midrule
\multicolumn{13}{l}{\textit{Navigation: instance-level classification}} \\
New classes & 2.13 & 0.97 & 3.73 & 0.48 & 6.30 & 0.49 & 2.18 & 0.97 & 6.30 & 0.49 & 6.10 & 0.95 \\
Illumination & 0.51 & 0.99 & 1.01 & 0.99 & 1.73 & 0.99 & 1.12 & 0.99 & 1.77 & 0.96 & 1.80 & 0.99 \\
Weather & 0.49 & 0.99 & 0.97 & 0.91 & 1.72 & 0.82 & 1.09 & 0.94 & 1.74 & 0.91 & 1.73 & 0.97 \\
\midrule
\multicolumn{13}{l}{\textit{Navigation: semantic segmentation}} \\
New classes & 0.52 & 0.97 & 0.77 & 0.96 & 0.98 & 0.96 & 0.46 & 0.96 & 1.00 & 0.97 & 0.71 & 0.97 \\
Illumination & 0.35 & 0.94 & 0.59 & 0.83 & 0.72 & 0.91 & 0.38 & 0.94 & 0.79 & 0.85 & 1.09 & 0.93 \\
Weather & 0.34 & 0.94 & 0.46 & 0.86 & 0.71 & 0.93 & 0.34 & 0.93 & 0.77 & 0.93 & 0.58 & 0.92 \\
\midrule
\multicolumn{13}{l}{\textit{Soft robot}} \\
Pressure & 1.73 & 0.06 & 1.32 & 0.07 & 1.88 & 0.06 & 1.16 & 0.06 & 2.12 & 0.07 & 2.16 & 0.06 \\
Illumination & 1.07 & 0.68 & 1.30 & 0.42 & 2.13 & 0.44 & 1.32 & 0.56 & 2.30 & 0.59 & 2.31 & 0.57 \\
\bottomrule
\end{tabular*}
\end{table*}

\begin{table}[t]
\centering
\color{newblue}
\caption{\new{Effects of disabling one controller mechanism at a time. Each entry reports the deadline-miss percentage, training throughput, and streaming accuracy for that round.}}
\label{tab:knob_ablation}
\renewcommand{\arraystretch}{1.15}
\setlength{\tabcolsep}{3pt}
\resizebox{\columnwidth}{!}{\begin{tabular}{lccc}
\hline
\textbf{Arm} & \textbf{Orin} & \shortstack{\textbf{Nano (unpinned)}\\\textbf{r1}} & \shortstack{\textbf{Nano (unpinned)}\\\textbf{r2}} \\
\hline
all on & $0.33$ / $408$ / $0.34$ & $0.79$ / $234$ / $0.32$ & $0.67$ / $236$ / $0.33$ \\
batch frozen & $0.33$ / $405$ / $0.36$ & $0.83$ / $238$ / $0.32$ & $1.09$ / $235$ / $0.32$ \\
interval frozen & $0.46$ / $412$ / $0.33$ & $0.85$ / $234$ / $0.30$ & $0.93$ / $234$ / $0.28$ \\
mode switching frozen & $0.01$ / $408$ / $0.29$ & $0.01$ / $225$ / $0.31$ & $0.01$ / $230$ / $0.30$ \\
safeguard off & $0.37$ / $530$ / $0.33$ & $0.64$ / $271$ / $0.36$ & $0.64$ / $279$ / $0.35$ \\
envelope off & $0.42$ / $431$ / $0.36$ & $0.51$ / $244$ / $0.30$ & $0.66$ / $235$ / $0.34$ \\
all off & $0.01$ / $512$ / $0.33$ & $0.01$ / $251$ / $0.29$ & $0.01$ / $250$ / $0.26$ \\
\hline
\end{tabular}}
\end{table}}

\takeaway{Component attribution}{\new{Concurrency and utility control improve the measured throughput--accuracy trade-off. Freezing TA/AA switching removes nearly all observed misses in the knob-level ablation; the safeguard affects training throughput and batch-dependent blocking.}
}

\begin{table}[t]
    \centering
    \renewcommand\arraystretch{1.0}
    \caption{Per-component runtime overhead of \Approach{}.}
    \resizebox{\columnwidth}{!}{
    \begin{tabular}{l|ccc|c|c|c}
    \toprule
    Benchmark & \new{UAM (ms)} & \new{Sched. (ms)} & \new{D-Buffer (ms)} & Exec (ms) & Energy (J) & Mem (MB) \\
    \midrule
    SplitCIFAR10 & 18 & 2 & 190 & 2210 & 33.15 & 1.68 \\
    SplitCIFAR100 & 18 & 2 & 195 & 2215 & 33.23 & 1.68 \\
    CORe50-NI & 14 & 8 & 156 & 2178 & 32.67 & 1.68 \\
    CORe50-NC & 17 & 8 & 176 & 2201 & 33.02 & 1.68 \\
    CORe50-NIC & 144 & 16 & 1540 & 3700 & 55.50 & 1.72 \\
    \bottomrule
    \end{tabular}
    }
    \label{tab:combined_overhead}
\end{table}

\new{\noindent\textbf{Runtime overhead.} Tab.~\ref{tab:combined_overhead} reports cumulative component costs on Orin. UAM plus scheduler cost $20$--$160$\,ms per benchmark run; double-buffer snapshot/swap cost is $156$--$1540$\,ms. Their sum is at most $1.7$\,s. Reported runtime-attributable energy is $32.7$--$55.5$\,J and peak bookkeeping memory is $1.68$--$1.72$\,MB. Converting energy to average power additionally requires the corresponding run duration.}

\subsection{Robotic Case Studies}
\label{subsec:robot_case_studies}

\begin{figure}[t]
  \centering
  \begin{subfigure}[b]{0.65\columnwidth}
    \includegraphics[width=\linewidth]{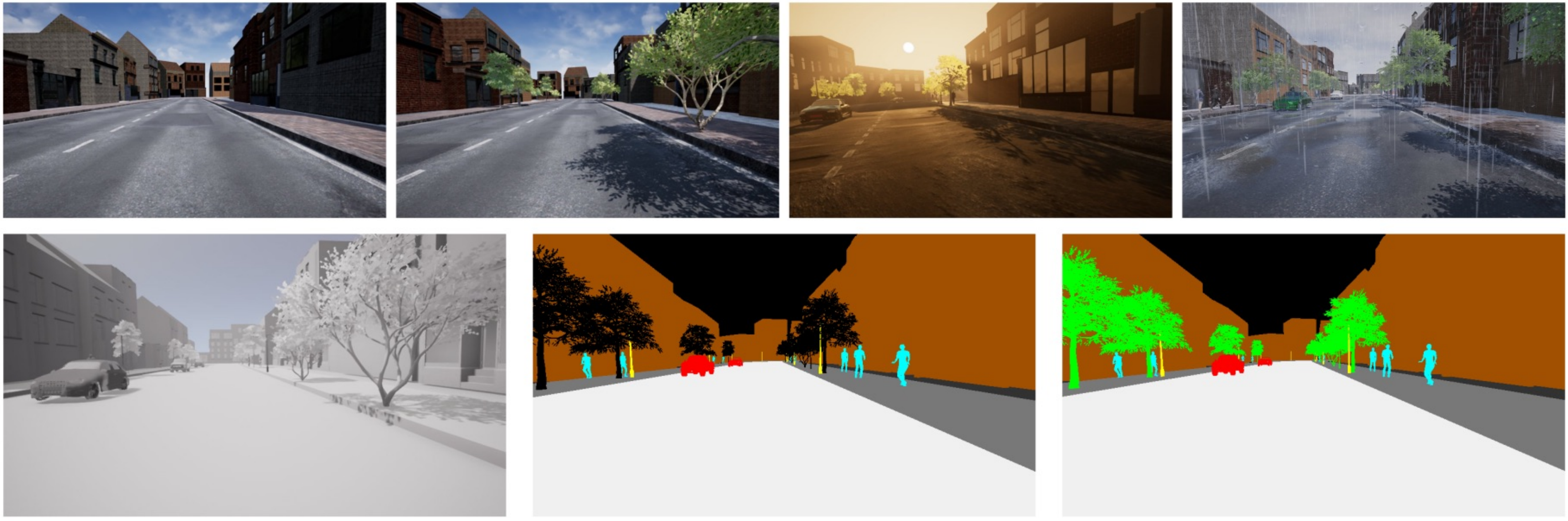}
    \caption{Navigation simulator.}
  \end{subfigure}
  \hfill
  \begin{subfigure}[b]{0.30\columnwidth}
    \includegraphics[pagebox=cropbox,width=\linewidth]{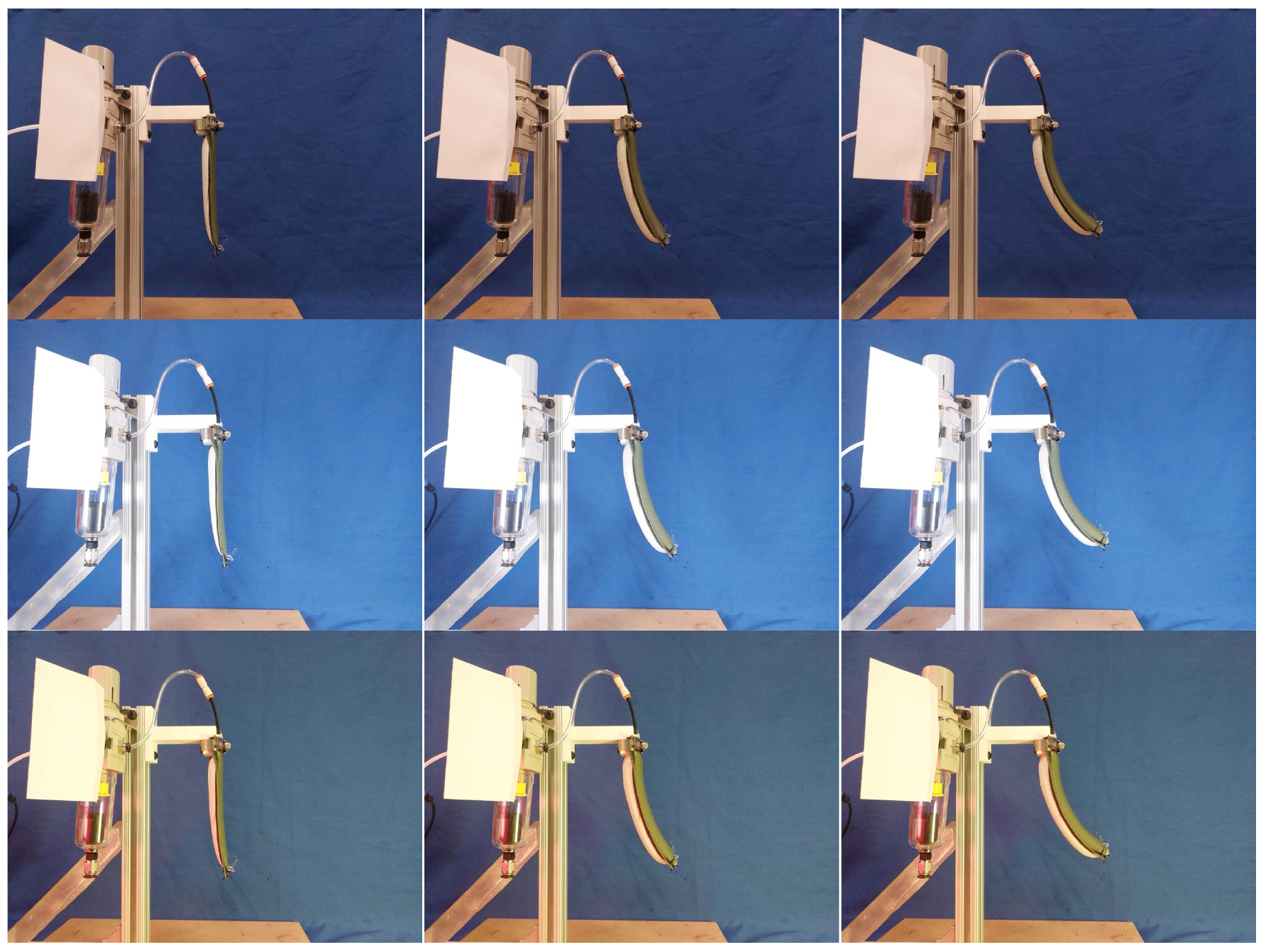}
    \caption{Soft robot.}
  \end{subfigure}
  \caption{Navigation scenes under changing lighting and weather (left) and a pneumatic actuator at different pressures and lighting levels (right).}
  \label{fig:case_platforms}
\end{figure}

We deployed ER on Jetson Orin for two perception workloads (Fig.~\ref{fig:case_platforms}). A navigation simulator lets us vary object classes, lighting, and weather for the same two tasks. On a physical soft robot, a camera observes a pneumatic actuator as its pressure or the surrounding illumination changes. Tab.~\ref{tab:case_platforms} reports the throughput and accuracy of all six methods on each stream.

\noindent\textbf{Simulated navigation.} Under changing illumination, \Approach{} raises classification throughput from $0.51$ to $1.80$ samples/s at the same $0.99$ streaming accuracy as Avalanche. Semantic segmentation is more expensive. Under the same shift, throughput rises from $0.35$ to $1.09$ samples/s while accuracy falls from $0.94$ to $0.93$. The fixed-configuration baseline shows why the choice of schedule depends on the shift. When new classes arrive, it trains at $6.30$ samples/s but classifies only $49\%$ of inputs correctly. The adaptive scheduler retains $6.10$ samples/s at $95\%$ accuracy. Under changing weather in segmentation, however, the fixed configuration gives both higher throughput and slightly higher accuracy.

\new{We also ran 21 consecutive navigation segmentation passes over 30 minutes on AGX Orin in MAXN mode with the fan at full speed. Across 1,815 one-second samples, junction temperature peaked at $53.94\,^{\circ}$C. GPU utilization averaged $2.1\%$ and briefly reached $99\%$. The longer ResNet-50 soak in Tab.~\ref{tab:energy} reached $69.7\,^{\circ}$C, illustrating how thermal headroom depends on the workload.}

\noindent\textbf{Physical soft robot.} Changes in illumination produce a larger tradeoff on the robot. \Approach{} trains at $2.31$ samples/s versus Avalanche's $1.07$, but streaming accuracy falls from $0.68$ to $0.57$. RECL reaches $0.56$ accuracy, while fixed concurrency reaches $0.59$ at nearly the adaptive scheduler's throughput. Under changing pressure, \Approach{} processes $2.16$ samples/s, but all six evaluated methods reach only $0.06$--$0.07$ accuracy. A control-loop deadline also requires bounds on inference service and arrivals.

\section{Related Work}

Online continual learning (OCL) updates models from streams while mitigating catastrophic forgetting~\citep{chaudhry2019continual,prabhu2023computationally,lopez2017gradient,DBLP:conf/wacv/YuWNLY26}, via rehearsal~\citep{chaudhry2019continual,rebuffi2017icarl}, gradient constraints~\citep{lopez2017gradient,chaudhry2018efficient,aljundi2019gradient}, and regularization~\citep{kirkpatrick2017overcoming,li2017learning}; see surveys~\citep{vodisch2023covio,vodisch2023codeps}. \Approach{} instead targets the \emph{system} dimension, co-scheduling on-device training and inference, and integrates with Avalanche~\citep{avalanche1} for diverse OCL algorithms.

System-level OCL optimization is underexplored and targets multi-GPU, offline-centric settings: Ekya~\citep{bhardwaj2022ekya} adapts offline CL (e.g., iCaRL~\citep{rebuffi2017icarl}) to video analytics with heavy profiling; RECL~\citep{khani2023recl} and AdaInf~\citep{shubha2023adainf} require complex model selection or structural changes for multi-model CL on server GPUs; LifeLearner~\citep{kwon2023lifelearner} optimizes hardware-level meta-CL. \new{\Approach{} addresses fine-grained concurrent OCL under single-embedded-GPU constraints.}

Real-time GPU scheduling~\citep{elliott2013gpusync,xiang2019dart,kang2021lalarand,gcaps_ecrts24,li2023mathrm,li2023red,li2023rt,li2025lemix}, heterogeneous CPU/GPU task mapping~\citep{li2021efficient}, and efficient on-device DNN execution~\citep{li2023mimonet} \new{provide timing analyses for scheduled GPU workloads. OCL adds changing training demand and runtime configuration. \Approach{} combines utility-driven control with an explicit inference-service contract and profiles the assumptions required by its timing envelopes.}

\new{The conference paper~\citep{li2026realtime} introduced \Approach{} and analyzed periodic inference with a fixed deadline. This article analyzes bursts and deadline changes, states the inference-service assumptions, and characterizes the hardware and controller.}

\section{Conclusion}

\new{We presented \Approach{}, a runtime that adapts concurrent on-device OCL to streaming accuracy and latency. \new{The analysis gives rounding-aware controller bounds and conditional inference-delay certificates for periodic and bursty arrivals. Hardware measurements show how batch choice, process variation, start-up behavior, and evaluation gating shape those certificates. Context changes additionally require bounded worker actuation and carry-in accounting.}}

\reinacknowledgments{Claude Opus 5.5 and Fable 5.2~\citep{claudeopus55,fable52} assisted with collaborative code development. GPT-6.2 Astra~\citep{gpt62astra} assisted with polishing the manuscript, including captions and explanatory prose, and arranging the order and layout of text, tables, and figures. The authors reviewed all content.}
\reinbibliography{rtss26}

@inproceedings{kang2021lalarand,
  title={Lalarand: Flexible layer-by-layer cpu/gpu scheduling for real-time dnn tasks},
  author={Kang, Woosung and Lee, Kilho and Lee, Jinkyu and Shin, Insik and Chwa, Hoon Sung},
  booktitle={2021 IEEE Real-Time Systems Symposium (RTSS)},
  pages={329--341},
  year={2021},
  organization={IEEE}
}

@inproceedings{gog2022d3,
  title={D3: a dynamic deadline-driven approach for building autonomous vehicles},
  author={Gog, Ionel and Kalra, Sukrit and Schafhalter, Peter and Gonzalez, Joseph E and Stoica, Ion},
  booktitle={Proceedings of the Seventeenth European Conference on Computer Systems},
  pages={453--471},
  year={2022}
}

@article{li2021efficient,
  title={Efficient algorithms for task mapping on heterogeneous CPU/GPU platforms for fast completion time},
  author={Li, Zexin and Zhang, Yuqun and Ding, Ao and Zhou, Husheng and Liu, Cong},
  journal={Journal of Systems Architecture},
  volume={114},
  pages={101936},
  year={2021},
  publisher={Elsevier}
}

@article{li2023mimonet,
  title={Mimonet: Multi-input multi-output on-device deep learning},
  author={Li, Zexin and He, Xiaoxi and Li, Yufei and Yang, Wei and Thiele, Lothar and Liu, Cong},
  journal={arXiv preprint arXiv:2307.11962},
  year={2023}
}

@article{avalanche1,
  title={Avalanche: A pytorch library for deep continual learning},
  author={Antonio Carta and Lorenzo Pellegrini and Andrea Cossu and Hamed Hemati and Vincenzo Lomonaco},
  journal={Journal of Machine Learning Research},
  volume={24},
  number={363},
  pages={1--6},
  year={2023},
  url={http://jmlr.org/papers/v24/23-0130.html}
}

@inproceedings{chaudhry2019continual,
  title={Continual learning with tiny episodic memories},
  author={Chaudhry, Arslan and Rohrbach, Marcus and Elhoseiny, Mohamed and Ajanthan, Thalaiyasingam and Dokania, P and Torr, P and Ranzato, M},
  booktitle={Workshop on multi-task and lifelong reinforcement learning},
  year={2019}
}

@article{aljundi2019gradient,
  title={Gradient based sample selection for online continual learning},
  author={Aljundi, Rahaf and Lin, Min and Goujaud, Baptiste and Bengio, Yoshua},
  journal={Advances in neural information processing systems},
  volume={32},
  year={2019}
}

@article{lopez2017gradient,
  title={Gradient episodic memory for continual learning},
  author={Lopez-Paz, David and Ranzato, Marc'Aurelio},
  journal={Advances in neural information processing systems},
  volume={30},
  year={2017}
}

@article{chaudhry2018efficient,
  title={Efficient lifelong learning with a-gem},
  author={Chaudhry, Arslan and Ranzato, Marc'Aurelio and Rohrbach, Marcus and Elhoseiny, Mohamed},
  journal={arXiv preprint arXiv:1812.00420},
  year={2018}
}

@article{kirkpatrick2017overcoming,
  title={Overcoming catastrophic forgetting in neural networks},
  author={Kirkpatrick, James and Pascanu, Razvan and Rabinowitz, Neil and Veness, Joel and Desjardins, Guillaume and Rusu, Andrei A and Milan, Kieran and Quan, John and Ramalho, Tiago and Grabska-Barwinska, Agnieszka and others},
  journal={Proceedings of the national academy of sciences},
  volume={114},
  number={13},
  pages={3521--3526},
  year={2017},
  publisher={National Acad Sciences}
}

@inproceedings{prabhu2023computationally,
  title={Computationally budgeted continual learning: What does matter?},
  author={Prabhu, Ameya and Al Kader Hammoud, Hasan Abed and Dokania, Puneet K and Torr, Philip HS and Lim, Ser-Nam and Ghanem, Bernard and Bibi, Adel},
  booktitle={Proceedings of the IEEE/CVF Conference on Computer Vision and Pattern Recognition},
  pages={3698--3707},
  year={2023}
}

@article{li2017learning,
  title={Learning without forgetting},
  author={Li, Zhizhong and Hoiem, Derek},
  journal={IEEE transactions on pattern analysis and machine intelligence},
  volume={40},
  number={12},
  pages={2935--2947},
  year={2017},
  publisher={IEEE}
}

@inproceedings{kwon2023lifelearner,
  title={Lifelearner: Hardware-aware meta continual learning system for embedded computing platforms},
  author={Kwon, Young D and Chauhan, Jagmohan and Jia, Hong and Venieris, Stylianos I and Mascolo, Cecilia},
  booktitle={Proceedings of the 21st ACM Conference on Embedded Networked Sensor Systems},
  pages={138--151},
  year={2023}
}

@inproceedings{pellegrini2020latent,
  title={Latent replay for real-time continual learning},
  author={Pellegrini, Lorenzo and Graffieti, Gabriele and Lomonaco, Vincenzo and Maltoni, Davide},
  booktitle={2020 IEEE/RSJ International Conference on Intelligent Robots and Systems (IROS)},
  pages={10203--10209},
  year={2020},
  organization={IEEE}
}

@inproceedings{vodisch2023covio,
  title={Covio: Online continual learning for visual-inertial odometry},
  author={V{\"o}disch, Niclas and Cattaneo, Daniele and Burgard, Wolfram and Valada, Abhinav},
  booktitle={2023 IEEE/CVF Conference on Computer Vision and Pattern Recognition Workshops (CVPRW)},
  pages={2464--2473},
  year={2023},
  organization={IEEE}
}

@article{vodisch2023codeps,
  title={Codeps: Online continual learning for depth estimation and panoptic segmentation},
  author={V{\"o}disch, Niclas and Petek, K{\"u}rsat and Burgard, Wolfram and Valada, Abhinav},
  journal={arXiv preprint arXiv:2303.10147},
  year={2023}
}

@inproceedings{bhardwaj2022ekya,
  title={Ekya: Continuous learning of video analytics models on edge compute servers},
  author={Bhardwaj, Romil and Xia, Zhengxu and Ananthanarayanan, Ganesh and Jiang, Junchen and Shu, Yuanchao and Karianakis, Nikolaos and Hsieh, Kevin and Bahl, Paramvir and Stoica, Ion},
  booktitle={19th USENIX Symposium on Networked Systems Design and Implementation (NSDI 22)},
  pages={119--135},
  year={2022}
}

@inproceedings{rebuffi2017icarl,
  title={icarl: Incremental classifier and representation learning},
  author={Rebuffi, Sylvestre-Alvise and Kolesnikov, Alexander and Sperl, Georg and Lampert, Christoph H},
  booktitle={2017 IEEE conference on computer vision and pattern recognition (CVPR)},
  pages={5533--5542},
  year={2017},
  organization={IEEE}
}

@article{ye2024person,
  title={Person re-identification for robot person following with online continual learning},
  author={Ye, Hanjing and Zhao, Jieting and Zhan, Yu and Chen, Weinan and He, Li and Zhang, Hong},
  journal={IEEE Robotics and Automation Letters},
  volume={9},
  number={11},
  pages={9151--9158},
  year={2024},
  publisher={IEEE}
}

@article{lee2024incremental,
  title={Incremental learning of retrievable skills for efficient continual task adaptation},
  author={Lee, Daehee and Yoo, Minjong and Kim, Woo Kyung and Choi, Wonje and Woo, Honguk},
  journal={Advances in neural information processing systems},
  volume={37},
  pages={17286--17312},
  year={2024}
}

@inproceedings{khani2023recl,
  title={{RECL}: Responsive {Resource-Efficient} continuous learning for video analytics},
  author={Khani, Mehrdad and Ananthanarayanan, Ganesh and Hsieh, Kevin and Jiang, Junchen and Netravali, Ravi and Shu, Yuanchao and Alizadeh, Mohammad and Bahl, Victor},
  booktitle={20th USENIX Symposium on Networked Systems Design and Implementation (NSDI 23)},
  pages={917--932},
  year={2023}
}

@inproceedings{shubha2023adainf,
  title={Adainf: Data drift adaptive scheduling for accurate and slo-guaranteed multiple-model inference serving at edge servers},
  author={Shubha, Sudipta Saha and Shen, Haiying},
  booktitle={Proceedings of the ACM SIGCOMM 2023 Conference},
  pages={473--485},
  year={2023}
}

@article{real2004mode,
  title={Mode change protocols for real-time systems: A survey and a new proposal},
  author={Real, Jorge and Crespo, Alfons},
  journal={Real-time systems},
  volume={26},
  number={2},
  pages={161--197},
  year={2004},
  publisher={Springer}
}

@article{gcaps_ecrts24,
  title={GCAPS: GPU context-aware preemptive priority-based scheduling for real-time tasks},
  author={Wang, Yidi and Liu, Cong and Wong, Daniel and Kim, Hyoseung},
  journal={arXiv preprint arXiv:2406.05221},
  year={2024}
}

@inproceedings{pedro1998schedulability,
  title={Schedulability analysis for mode changes in flexible real-time systems},
  author={Pedro, Paulo and Burns, Alan},
  booktitle={Proceeding. 10th EUROMICRO Workshop on Real-Time Systems (Cat. No. 98EX168)},
  pages={172--179},
  year={1998},
  organization={IEEE}
}

@inproceedings{elliott2013gpusync,
  title={GPUSync: A framework for real-time GPU management},
  author={Elliott, Glenn A. and Ward, Bryan C. and Anderson, James H.},
  booktitle={2013 IEEE 34th Real-Time Systems Symposium},
  pages={33--44},
  year={2013},
  organization={IEEE}
}

@inproceedings{xiang2019dart,
  title={Pipelined data-parallel CPU/GPU scheduling for multi-DNN real-time inference},
  author={Xiang, Yecheng and Kim, Hyoseung},
  booktitle={2019 IEEE Real-Time Systems Symposium (RTSS)},
  pages={392--405},
  year={2019},
  organization={IEEE}
}

@inproceedings{DBLP:conf/wacv/YuWNLY26,
  title={More than memory savings: zeroth-order optimization mitigates forgetting in continual learning},
  author={Wanhao Yu and
Zheng Wang and
Shuteng Niu and
Sen Lin and
Li Yang},
  booktitle={2026 IEEE/CVF Winter Conference on Applications of Computer Vision (WACV)},
  pages={4766--4776},
  year={2026},
  publisher={{IEEE}},
  url={https://doi.org/10.1109/WACV61042.2026.00463},
  doi={10.1109/WACV61042.2026.00463},
  bibsource={dblp computer science bibliography, https://dblp.org}
}

@inproceedings{li2023red,
  title={Red: A systematic real-time scheduling approach for robotic environmental dynamics},
  author={Li, Zexin and Ren, Tao and He, Xiaoxi and Liu, Cong},
  booktitle={2023 IEEE Real-Time Systems Symposium (RTSS)},
  pages={210--223},
  year={2023},
  organization={IEEE}
}

@inproceedings{li2023mathrm,
  title={$\mathrm {R}^{3} $: On-Device Real-Time Deep Reinforcement Learning for Autonomous Robotics},
  author={Li, Zexin and Samanta, Aritra and Li, Yufei and Soltoggio, Andrea and Kim, Hyoseung and Liu, Cong},
  booktitle={2023 IEEE Real-Time Systems Symposium (RTSS)},
  pages={131--144},
  year={2023},
  organization={IEEE}
}

@article{li2023rt,
  title={Rt-lm: Uncertainty-aware resource management for real-time inference of language models},
  author={Li, Yufei and Li, Zexin and Yang, Wei and Liu, Cong},
  journal={arXiv preprint arXiv:2309.06619},
  year={2023}
}

@inproceedings{li2025lemix,
  title={LeMix: Unified scheduling for LLM training and inference on multi-GPU systems},
  author={Li, Yufei and Li, Zexin and Zhu, Yinglun and Liu, Cong},
  booktitle={2025 IEEE Real-Time Systems Symposium (RTSS)},
  pages={566--579},
  year={2025},
  organization={IEEE}
}

@inproceedings{buttazzo1998elastic,
  title={Elastic task model for adaptive rate control},
  author={Buttazzo, Giorgio C and Lipari, Giuseppe and Abeni, Luca},
  booktitle={Proceedings 19th IEEE Real-Time Systems Symposium (Cat. No. 98CB36279)},
  pages={286--295},
  year={1998},
  organization={IEEE}
}

@article{buttazzo2002elastic,
  title={Elastic scheduling for flexible workload management},
  author={Buttazzo, Giorgio C and Lipari, Giuseppe and Caccamo, Marco and Abeni, Luca},
  journal={IEEE Transactions on Computers},
  volume={51},
  number={3},
  pages={289--302},
  year={2002},
  publisher={IEEE}
}

@inproceedings{thiele2000rtc,
  title={Real-time calculus for scheduling hard real-time systems},
  author={Thiele, Lothar and Chakraborty, Samarjit and Naedele, Martin},
  booktitle={2000 IEEE international symposium on circuits and systems (ISCAS)},
  volume={4},
  pages={101--104},
  year={2000},
  organization={IEEE}
}

@book{leboudec2001network,
  title={Network calculus: a theory of deterministic queuing systems for the internet},
  editor={Le Boudec, Jean-Yves and Thiran, Patrick},
  year={2002},
  publisher={Springer Berlin Heidelberg},
  address={Berlin, Heidelberg}
}

@article{lu2002feedback,
  title={Feedback control real-time scheduling: Framework, modeling, and algorithms},
  author={Lu, Chenyang and Stankovic, John A. and Son, Sang H. and Tao, Gang},
  journal={Real-Time Systems},
  volume={23},
  number={1},
  pages={85--126},
  year={2002},
  publisher={Springer}
}

@inproceedings{li2026realtime,
  title={Real-Time Continual Learning on Embedded {GPUs}},
  author={Li, Zexin and Seo, Dongjoo and Dutt, Nikil and Sheng, Jun and Liu, Cong},
  booktitle={[RTSS'26] 47th IEEE Real-Time Systems Symposium (accepted)},
  year={2026}
}

@misc{claudeopus55,
  title = {{Claude Opus 5.5}},
  howpublished = {AI model}
}

@misc{fable52,
  title = {{Fable 5.2}},
  howpublished = {AI model}
}

@misc{gpt62astra,
  title = {{GPT-6.2 Astra}},
  howpublished = {AI model}
}
\end{document}